\documentclass{article}
\usepackage{iclr2027_conference,times}

\usepackage{amsmath,amsfonts,bm}

\def\eqref#1{equation~\ref{#1}}

\def\1{\bm{1}}

\DeclareMathAlphabet{\mathsfit}{\encodingdefault}{\sfdefault}{m}{sl}
\SetMathAlphabet{\mathsfit}{bold}{\encodingdefault}{\sfdefault}{bx}{n}

\renewcommand{\eqref}[1]{(\ref{#1})}

\usepackage{hyperref}
\usepackage{booktabs}
\usepackage{array}
\usepackage{algorithm}
\usepackage{algpseudocode}
\usepackage{graphicx}
\usepackage{wrapfig}
\usepackage{adjustbox}
\usepackage{multirow}
\usepackage{url}
\usepackage[most]{tcolorbox}
\definecolor{pbar}{HTML}{1F3A5F}
\definecolor{pbg}{HTML}{F4F6FA}
\definecolor{pvar}{HTML}{B03A2E}
\newcommand{\pv}[1]{\textcolor{pvar}{\{#1\}}}
\usepackage[normalem]{ulem}
\newtcolorbox{promptbox}[1]{enhanced, colback=pbg, colframe=pbar, boxrule=0.5pt, arc=2pt,
  title={\small\bfseries #1}, coltitle=white, colbacktitle=pbar,
  left=4pt, right=4pt, top=3pt, bottom=3pt, fontupper=\ttfamily\footnotesize}

\title{DuplexKV: Understanding and Learning KV Cache Eviction in Full-Duplex Speech Models}

\author{Jungwon Choi$^{1}$\thanks{Work done during an internship at Kakao.}\quad Saehoon Kim$^{2}$\quad Byungseok Roh$^{2}$\quad Juho Lee$^{1}$ \\
$^{1}$KAIST AI\quad $^{2}$Kakao \\
{\small\texttt{\{jungwon.choi,juholee\}@kaist.ac.kr}, \texttt{\{sam.shkim,peter.brain\}@kakaocorp.com}}
}

\iclrfinalcopy
\begin{document}

\maketitle

\begin{abstract}
Full-duplex spoken dialogue models listen and speak at once, and every audio frame of both speakers appends key-value states to the cache, so its memory grows with elapsed session time, even during silence, rather than only with the amount of speech exchanged.
We first analyze what this cache holds on two full-duplex models, MiniCPM-o 4.5 and Raon-SpeechChat.
The cost of losing a token depends not only on its recency and accumulated attention but also on its content and on whether the token belongs to the user or to the agent.
Eviction under a budget can also leave the model taking the turn while the reply loses its content, a failure that the next-token loss tracks poorly because the loss scores a given reply token by token rather than the reply that the model generates under eviction.
We propose DuplexKV, a lightweight $L_0$-Gate trained jointly with the backbone under a fixed cache budget with an $L_0$-regularized objective and combined with attention and recency at inference, together with Judged Eviction Tuning (JET), which tunes the gate on an LLM judge's verdicts about the replies the model generates.
On the user interruption task of Full-Duplex-Bench, DuplexKV with JET attains the highest judge score among prior eviction policies on both backbones even at small budgets, responding to almost every interruption, and its advantage grows as conversations become longer.
\end{abstract}

\section{Introduction}
\label{sec:intro}

Full-duplex spoken dialogue models listen and speak at the same time, so a user can interrupt, backchannel or take the turn while the model is still talking \citep{defossez2024moshi, veluri2024beyond, cui2026minicpm, kim2026raon}.
The audio of both speakers enters the model at a fixed frame rate, and every frame appends tokens to the key-value cache whether or not anyone is speaking.
The cache of a session therefore grows with elapsed time, even during silence, rather than only with the amount of speech exchanged.
Across sessions, the memory a server needs grows with the number of sessions it holds at once \citep{zhang2023h2o}.
Long conversations and many concurrent users are possible only with a bounded cache.
Commercial realtime speech services already bound the context, and they do so by discarding the oldest content first.
Audio sessions are either limited to 15 minutes unless the oldest tokens are removed by a sliding window \citep{google2026liveapi}, or continued while the oldest messages are truncated once the context window is full \citep{openai2025realtime}.

Discarding the oldest tokens first assumes that they are the least needed.
The KV cache eviction literature replaces this assumption with finer criteria.
Training-free methods rank cached tokens by statistics derived from attention \citep{zhang2023h2o, li2024snapkv, oren2024transformers}.
Learned methods train the ranking toward a target retention ratio, an attention-derived importance target, or the output of the Full KV cache \citep{ancucki2025inferencetime, bui2026cache, huang2024locret, zhou2026lkv}.
These criteria were developed mainly for text language models.
Their extensions to images \citep{chen2024image, Song_2026_CVPR} and audio \citep{wang2026audiokv, jia2026voxzip} compress an input that precedes the response, not a stream to which two speakers write at the same time.
The cache of a full-duplex model instead interleaves the audio of two speakers, much of it written during silence, with a few tokens that govern turn-taking.
We therefore ask what a full-duplex cache holds and whether recency, attention or a learned target reflects what the model needs to keep.

\vspace{5em}
We examine this question on two full-duplex models with opposite speech-generation designs, MiniCPM-o 4.5 and Raon-SpeechChat.
MiniCPM-o 4.5 decodes the speech of the agent from hidden states outside the cache, whereas Raon-SpeechChat writes the speech of the agent back into the cache, and both models write the user and the agent to separate positions of the cache.
We find that the cost of losing a token depends on its content and on whether the token belongs to the user or to the agent, and that turn-control tokens, a few percent of the cache, are among the most costly to lose.
Existing policies rank tokens by the time of writing or by accumulated attention, which leave out the content and the speaker of a token.
Eviction under a budget can also leave the model taking the turn while the reply loses its content, a failure that the next-token loss tracks poorly because the loss scores a given reply token by token rather than the reply that the model generates under eviction.

\begin{figure}[t]
  \centering
  \includegraphics[width=\linewidth]{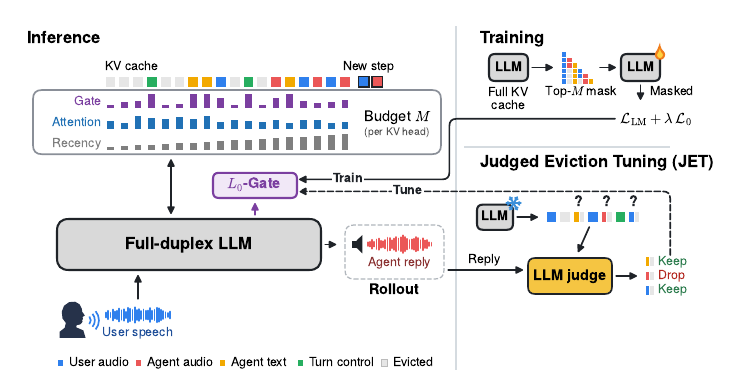}
  \vspace{-20pt}
  \caption{Overview of DuplexKV and JET.
  At inference, each KV head keeps the $M$ tokens with the highest rank-aggregated score of the gate, attention and recency.
  In JET the LLM judge labels only the tokens that some KV heads retain and others evict, marked with a question mark.}
  
  \label{fig:overview}
  \vspace{-15pt}
\end{figure}

Motivated by these findings, we propose DuplexKV (Figure~\ref{fig:overview}), which learns what a full-duplex model should keep in its KV cache under the budget of inference.
A lightweight $L_0$-Gate is trained jointly with the backbone under a fixed cache budget, so that its loss reflects the evictions the gate itself causes.
Because this loss scores a given reply rather than the reply generated under eviction, we further introduce Judged Eviction Tuning (JET), which tunes the gate on an LLM judge's verdicts about the reply the model actually produced.
Language models already decide which memories an agent retains \citep{park2023generative, packer2023memgpt}, and preference labels produced by language models train dialogue models about as effectively as human labels \citep{lee2024rlaif}, which suggests that the verdicts of an LLM judge are a usable training signal.

We evaluate DuplexKV on the user interruption task of Full-Duplex-Bench v1.0 (FDB v1.0) against prior eviction policies.
With JET, DuplexKV attains the highest judge score on both backbones at $M \in \{32, 64\}$, responding to almost every interruption, whereas on Raon-SpeechChat competitive baselines leave many interruptions unanswered.
On MiniCPM-o 4.5 sessions of up to 24 minutes, its advantage over the baselines grows as the session lengthens.

Our contributions are as follows.
\begin{itemize}
  \item We analyze what the KV cache of a full-duplex model contains and what losing each part of it costs, on two backbones with opposite speech-generation designs.
  \item We propose DuplexKV, an $L_0$-Gate trained jointly with the backbone under a cache budget and combined with attention and recency, whose gain grows in long sessions.
  \item We introduce JET, which tunes the gate on LLM judge verdicts at the eviction boundary, and DuplexKV + JET outperforms prior policies on both backbones.
\end{itemize}

\section{Preliminaries}
\label{sec:prelim}

\subsection{Full-duplex generation}

Following \citet{chen2025turn}, an agent $\mathcal{A}$ interacts with an environment $\mathcal{E}$, and a discretizer $\mathcal{T}$ maps the continuous audio of both speakers onto two sequences aligned on a common frame index $t = 1, \dots, T$,
\begin{equation}
  S^{\mathcal{E}} = (e_1, \dots, e_T), \qquad
  S^{\mathcal{A}} = (a_1, \dots, a_T).
\end{equation}
In the conditional formulation, the agent emits
\begin{equation}
  a_t \sim P\big(a_t \mid S^{\mathcal{E}}_{\le t},\, S^{\mathcal{A}}_{<t};\, \theta\big).
  \label{eq:fd}
\end{equation}
We write $\mathcal{X}_t = S^{\mathcal{E}}_{\le t} \cup S^{\mathcal{A}}_{<t}$ for the session tokens on which the agent conditions at step $t$, and call one increment of the common frame index $t$ a step.
Frames are produced regardless of whether the user or the agent is speaking, and $T$ grows with session length rather than the number of turns.

\subsection{Cached tokens and types}

We write $j$ for a cached token, that is, the key and value vectors at one position of the sequence, $\tau(j) \in \{1, \dots, T\}$ for the step in which the token was written, and $\rho(j)$ for the type of the token.
Let $\mathcal{K}_t$ denote the set of tokens retained after step $t$, and $M$ the budget in tokens per KV head.

The five types are user audio, agent audio, agent text, turn control and the prefix $\mathcal{P}$ (Appendix~\ref{app:backbones}).
Turn control consists of the special tokens that govern turn-taking, and the prefix holds the system prompt cached before the session begins, does not count toward $M$ and is never evicted.
We name the audio types by modality rather than by speech, because a token is written at every frame, including frames in which the corresponding speaker is silent.

\subsection{Full-duplex backbones}

We study MiniCPM-o 4.5 \citep{cui2026minicpm} and Raon-SpeechChat \citep{kim2026raon}, two open-weight models that write the streams of the user and the agent to separate positions of a single cache, which an analysis by token type requires (Appendix~\ref{app:backbones}).
Moshi \citep{defossez2024moshi}, by contrast, sums the embeddings of all streams into one position per frame, so the audio of one speaker cannot be retained without the other.
The two backbones differ in where the speech of the agent is generated, which sets the types that occupy the cache and their rates.
MiniCPM-o 4.5 writes ten user audio tokens, two chunk markers, one turn-control token, at most one stop token and the agent text of each one-second step, and decodes the speech of the agent from hidden states outside the cache.
Raon-SpeechChat writes one user audio token, one agent audio token and at most one agent text or turn-control token, the turn state, in each 80\,ms frame, so the audio of the agent enters the cache at every frame, including frames in which the agent listens.
A session of $n$ seconds therefore writes at least $13n$ tokens on MiniCPM-o 4.5 and $25n$ on Raon-SpeechChat (Table~\ref{tab:step}).
Without eviction the cache grows linearly with elapsed time, and since the length of a streaming session is unknown while the session runs, the budget is an absolute number of tokens rather than a fraction of the prompt length as in long-context inference.

\section{Analysis of the full-duplex KV cache}
\label{sec:analysis}
\vspace{-0.5em}
We measure what the KV cache of a full-duplex model contains and what losing each part costs on MiniCPM-o 4.5 and Raon-SpeechChat, and derive from the measurements the design of DuplexKV and JET, using the judge score and the takeover rate (TOR) defined in Section~\ref{sec:setup}.
\vspace{-0.4em}
\subsection{Recency and the sliding window}
\label{sec:an-composition}
\vspace{-0.4em}
At small budgets the most recent tokens do not hold everything a reply needs.
Sliding-window services and StreamingLLM \citep{xiao2024efficient} assume that the tokens a reply needs are recent.
A window of the $M$ most recent tokens covers $M$ divided by the token rate, 2.0\,s of the session on MiniCPM-o 4.5 and 1.2\,s on Raon-SpeechChat at $M=32$ (Appendix~\ref{app:composition}).
Inference with recency as the only channel on the backbones trained with DuplexKV (Section~\ref{sec:method}) lowers the judge score below that of DuplexKV by 2.13 at $M=32$ and 0.37 at $M=64$ on MiniCPM-o 4.5 and by 2.39 and 0.80 on Raon-SpeechChat (Table~\ref{tab:ft-baselines}).
We therefore keep recency as a channel, and the rest of this section examines the older tokens.
\vspace{-0.4em}
\subsection{Cost of removing each token type}
\label{sec:an-removal}
\begin{wrapfigure}{r}{0.45\linewidth}
  \vspace{-15pt}
  \centering
  \includegraphics[width=\linewidth]{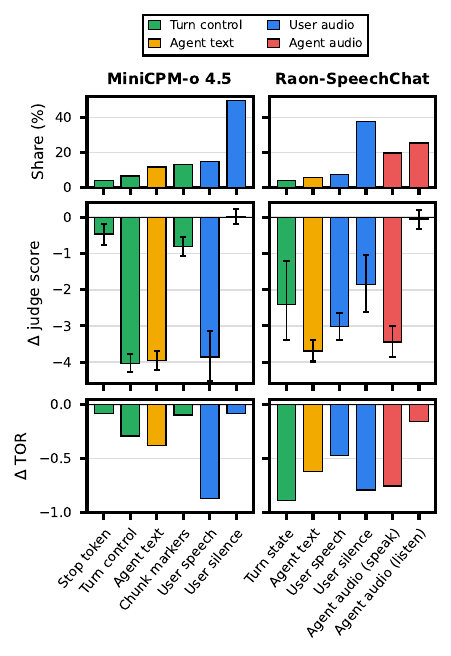}
  \vspace{-25pt}
  \caption{Effect of removing each token type from the Full KV cache on FDB v1.0 user interruption, with 95\% paired intervals.}
  \label{fig:removal}
  \vspace{-8pt}
\end{wrapfigure}

\vspace{-0.4em}
The cost of losing a token depends on its content and its stream rather than on its share of the cache.
In KV cache eviction for LLMs, structural tokens are evicted first by a learned retention score \citep{bui2026cache} and retained longest by attention-based ranking \citep{oren2024transformers}.
We remove all tokens of one type from the Full KV cache and compare the judge score and the takeover rate on FDB v1.0 user interruption, where audio fills 64.8\% of the cache on MiniCPM-o 4.5 and 90.4\% on Raon-SpeechChat (Figure~\ref{fig:removal}).

On MiniCPM-o 4.5, removing the turn-control tokens, 6.5\% of the session, lowers the judge score by 4.03, the same drop as removing all user audio, and on Raon-SpeechChat removing the turn state, 4.0\% of the session, lowers the takeover rate from 0.935 to 0.050.
These results favor retaining turn-control tokens over evicting them first.
Among audio tokens the stream matters as well as speech activity.
On Raon-SpeechChat, removing the user audio written while the user is silent lowers the judge score by 1.86, removing the agent audio written while the agent listens, 25.4\% of the session, lowers it by 0.05, and removing the agent audio written while the agent speaks lowers it by 3.44.

Ranking by accumulated attention \citep{zhang2023h2o} assumes that this statistic measures importance, but in a growing cache the number of queries that a token receives grows with the number $n_j$ of tokens written after it.
Under the Full KV cache, the accumulated attention increases with $n_j$ for every token type on both backbones, whereas the mean attention per query decreases for most types (Appendix~\ref{app:attn-age}), so accumulated attention favors old tokens, the opposite of recency.
Selecting among the older tokens requires the content and the stream of each token, which motivates a score computed from the representation of each token.
\vspace{-0.7em}
\subsection{Failure modes under a budget}
\label{sec:an-behavior}
\vspace{-0.7em}
Learned eviction methods are trained on the next-token loss or on agreement with the output of the Full KV cache \citep{ancucki2025inferencetime, bui2026cache, zhou2026lkv, althoubi2026distillcache}, and the language-modeling term of our objective is of the same kind, so these objectives presume that the damage of an eviction appears in the likelihood of the reply.
Removing a whole type of token lowers the takeover rate and the judge score together, whereas eviction under a budget can leave turn-taking intact while the reply loses its content, becoming fragmentary or answering a different question (Figure~\ref{fig:examples} in Appendix~\ref{app:examples}).
Across our settings, replies that keep the takeover rate within 0.05 of the Full KV cache but lose at least one point of judge score arise only under budget eviction, on both backbones, and in none of the 16 type removals.
When we force the reply generated with the Full KV cache under each intervention, the change in loss on its word tokens has a rank correlation with the change in judge score of $-0.76$ on MiniCPM-o 4.5 and $-0.23$ on Raon-SpeechChat (Appendix~\ref{app:loss-behavior}), and the loss tracks the score least where turn-taking stays intact.
On Raon-SpeechChat, for example, inference without the recency channel raises the loss by 2.23 at $M=32$ but by only 0.11 at $M=256$, where the judge score still falls by 2.59 with the takeover rate within 0.02.
On MiniCPM-o 4.5, removing the chunk markers and stop tokens lowers the judge score by 1.36 while the loss on word tokens falls by 0.10.
The loss scores the likelihood of a fixed reply, whereas these failures lie in the reply the model generates, so JET takes its training signal from that reply (Section~\ref{sec:jet}).

\section{DuplexKV}
\label{sec:method}

\subsection{Problem formulation}
\label{sec:problem}

We seek a retained set $\mathcal{K}_t \subseteq \mathcal{X}_t$ with $|\mathcal{K}_t| \le M$ for which $P(a_t \mid \mathcal{K}_t; \theta)$ approximates $P(a_t \mid \mathcal{X}_t; \theta)$.
Writing $z^{(t)}_j \in \{0, 1\}$ for the indicator that token $j$ is retained after step $t$, the corresponding training problem is
\begin{equation}
  \min_{z} \; \mathcal{L}_{\mathrm{LM}}(z)
  \quad \text{subject to} \quad \textstyle\sum_{j:\,\tau(j) \le t} z^{(t)}_j \le M
  \ \text{ and } \ z^{(t)}_j \le z^{(t-1)}_j \quad \text{for } \tau(j) < t .
  \label{eq:problem}
\end{equation}
Here $\mathcal{L}_{\mathrm{LM}}(z)$ is the next-token loss on the output tokens of the agent when each step attends only to the retained tokens, defined in Eq.~\eqref{eq:lm}.
The second constraint prevents an evicted token from returning to the cache, since a policy that may reselect any $M$ past tokens at each step must store all of them.
This problem cannot be solved directly, for two reasons.
First, $z$ is not a parameter that can be learned, because each token is created at inference time within a session that was not observed during training.
Second, the constraint is combinatorial.
We address the first by amortizing $z$ into an $L_0$-Gate that scores each token from its representation (Section~\ref{sec:gate}), and the second by imposing the constraint exactly during training with a top-$M$ rule on the gate score, with gradients reaching the gate through a straight-through estimator (Section~\ref{sec:training}).
At inference, the gate is combined with attention and recency in each KV head (Section~\ref{sec:inference}).
Because $\mathcal{L}_{\mathrm{LM}}$ scores the recorded agent turn rather than the generated reply, we introduce JET, which tunes the trained gate on an LLM judge's verdicts about tokens at the eviction boundary (Section~\ref{sec:jet}).

\subsection{Amortized \texorpdfstring{$L_0$}{L0}-Gate}
\label{sec:gate}

Let $\mathbf{h}_j \in \mathbb{R}^{d}$ be the last-layer representation of token $j$, computed with the Full KV cache during training and under eviction at inference.
A single head $g_{\boldsymbol\phi}$, shared across layers and KV heads, maps the representation of each token to a scalar retention logit,
\begin{equation}
  \log\alpha_j = g_{\boldsymbol\phi}\big(\mathbf{h}_j\big).
  \label{eq:gate}
\end{equation}
Because $g_{\boldsymbol\phi}$ reads the representation rather than storing a value per token, it assigns a logit to tokens of sessions that were never seen during training.
The head consists of an RMSNorm and a single linear projection, which adds fewer than $10^4$ parameters to the backbone.

\subsection{Training under a cache budget}
\label{sec:training}

\paragraph{Budget mask.}
\label{sec:inference-mask}
During training, the cache retains the $M$ tokens with the largest gate logits among those still present and evicts the others.
Writing $\mathcal{N}_t$ for the tokens written at step $t$, the retained set evolves as
\begin{equation}
  \mathcal{K}_t = \operatorname{Top}_M\big(\mathcal{K}_{t-1} \cup \mathcal{N}_t ;\, \log\alpha\big),
  \qquad \mathcal{K}_0 = \emptyset,
  \label{eq:topk}
\end{equation}
where $\operatorname{Top}_M(\mathcal{S}; \log\alpha)$ returns the $M$ elements of $\mathcal{S}$ with the largest $\log\alpha$, or all of $\mathcal{S}$ when $|\mathcal{S}| \le M$.
The indicator $z_j^{(t)} = \mathbf{1}[j \in \mathcal{K}_t]$ therefore satisfies the constraint of Eq.~\eqref{eq:problem} at every step.

A query at step $t$ attends to the prefix, to $\mathcal{K}_t$ and to the tokens of steps $t-1$ and $t$, which are exempt from the budget mask, and all other tokens are masked out of attention.
The mask is shared by all layers and KV heads.
The rule in Eq.~\eqref{eq:topk} has no useful gradient, so we use the straight-through estimator.
The forward pass uses the hard indicator $z_j^{(t)}$, and the backward pass replaces its derivative with that of $\sigma(\log\alpha_j)$ (Appendix~\ref{app:ste}).
The gate is thus trained on the loss induced by its own ranking.
We build the training mask from the gate logit rather than from the combined score of Eq.~\eqref{eq:infer-score}, so that every eviction during training is a decision of the gate (Appendix~\ref{app:ste}).
Under the combined score most training evictions would be decided by attention and recency, and the straight-through estimator would still pass their cost to the gate logits, fitting the gate to correct the two statistics rather than to rank tokens by the cost of losing them.
Figure~\ref{fig:budget-mask} in Appendix~\ref{app:ste} shows the resulting mask on both backbones.

\newpage
\paragraph{Two-pass training without rollout.}
\label{sec:twopass}
An ordinary forward pass retains every token and therefore provides no signal about the cost of an eviction.
The mask cannot be derived within the pass that it applies to, because a parallel forward needs the mask of every step before its first layer is computed, whereas the gate reads the last layer.
Deriving the mask step by step would require one forward per step, as in a rollout.
We instead run the backbone twice, each time over the whole session at once.
The first pass keeps the Full KV cache, carries no gradient ($\operatorname{sg}$, stop-gradient), and supplies the representations $\mathbf{h}_j$ from which the gate scores every token.
The second pass runs the backbone under the mask that those scores imply, and the losses below are taken on its output.
For a fixed mask, the second pass matches step-by-step decoding with the same evictions under teacher forcing, since every query attends to the same keys at the same positions, except that an evicted key keeps an attention weight scaled by $\epsilon = 10^{-6}$ (Eq.~\eqref{eq:ste}) and the tokens of the preceding step stay visible (Appendix~\ref{app:parity}).
Beyond these two exceptions, the approximation lies in the scores.
During training the gate reads representations computed with the Full KV cache, whereas at inference the gate reads representations computed under eviction, and the two yield the same mask whenever they select the same $M$ tokens (Appendix~\ref{app:gate-states}).
Algorithm~\ref{alg:twopass} in Appendix~\ref{app:ste} summarizes one training step.

\paragraph{$L_0$-regularized objective.}
\label{sec:objective}
The objective combines two terms.
The first is the next-token loss of the masked pass on the agent's output tokens,
\begin{equation}
  \mathcal{L}_{\mathrm{LM}} = -\frac{1}{Z} \sum_{i \in \mathcal{O}} \omega_{\rho(i)} \log P\big(x_i \mid x_{\mathcal{R}_i};\, \theta\big),
  \label{eq:lm}
\end{equation}
where $\mathcal{O}$ is the set of agent output tokens, $\mathcal{R}_i$ is the set of earlier positions visible to token $i$ under the budget mask, $\omega_{\rho(i)}$ is the loss weight of its type, and $Z$ normalizes over the batch as in the released training code of each backbone.
On Raon-SpeechChat the next-token loss also covers the audio codes of the agent (Appendix~\ref{app:impl}).
This term is the only one that measures the value of the retained tokens, and reaches the gate through the straight-through estimator.

For the second term we follow \citet{louizos2018learning} and treat each token as having a gate that is open with probability
\begin{equation}
  p_j = \sigma\!\left(\log\alpha_j - \beta \log \frac{-\gamma}{\zeta}\right),
\end{equation}
which is the probability that a hard concrete variable with location $\log\alpha_j$, temperature $\beta$ and stretch interval $(\gamma, \zeta)$ is nonzero.
Averaging over the set $\mathcal{V}$ of tokens that the gate scores gives
\begin{equation}
  \mathcal{L}_{0} = \frac{1}{|\mathcal{V}|} \sum_{j \in \mathcal{V}} p_j ,
\end{equation}
the expected fraction of open gates.
Because the budget is already enforced by Eq.~\eqref{eq:topk}, this term does not set how many tokens are retained.
The $L_0$ term penalizes retention and lowers the logits of tokens that the language-modeling loss does not support, which separates the scores of tokens outside the top $M$.
The gate and the backbone are trained jointly on
\begin{equation}
  \mathcal{L} = \mathcal{L}_{\mathrm{LM}} + \lambda\, \mathcal{L}_{0} .
  \label{eq:stage1}
\end{equation}

\subsection{Rank-aggregated eviction at inference}
\label{sec:inference}

Let $\ell = 1, \dots, L$ index layers and $h = 1, \dots, H$ index KV heads.
The gate is one of three channels, and each KV head ranks its candidate tokens by a weighted sum of their percentile ranks,
\begin{equation}
  s^{(\ell,h)}_j = w_g\, \Pi^{(\ell,h)}(\log\alpha)_j
                 + w_a\, \Pi^{(\ell,h)}(A^{(\ell,h)})_j
                 + w_d\, \Pi^{(\ell,h)}(d)_j .
  \label{eq:infer-score}
\end{equation}
Here $A^{(\ell,h)}_j$ is the attention that token $j$ has accumulated over the queries processed before the current eviction, summed over the query heads grouped with KV head $h$ of layer $\ell$, and $d_j = -n_j$, where $n_j$ is the number of tokens written after token $j$, so that $\Pi^{(\ell,h)}(d)$ ranks the most recent tokens highest.
The operator $\Pi^{(\ell,h)}$ maps a channel to its percentile rank among the candidates of that head, with tied values sharing their mean rank, so each weight sets the share of the decision given to its channel rather than a scale on the channel's own units.
The tokens $\mathcal{N}_t$ of the current step, which are not yet candidates, are kept and count toward the budget, and each head fills the remaining slots with the earlier tokens of the largest score,
\begin{equation}
  \mathcal{K}^{(\ell,h)}_t = \mathcal{N}_t \cup \operatorname{Top}_{M - |\mathcal{N}_t|}\big(\mathcal{K}^{(\ell,h)}_{t-1} ;\, s^{(\ell,h)}\big),
  \label{eq:infer-topk}
\end{equation}
and the remaining tokens are evicted from that head's cache.
We refer to Eqs.~\eqref{eq:infer-score} and \eqref{eq:infer-topk} as the eviction policy of DuplexKV.
The gate and recency channels take the same raw value in every layer and head, so differences between the retained sets of heads originate in the attention channel.

\subsection{Judged eviction tuning}
\label{sec:jet}

Of the three channels in Eq.~\eqref{eq:infer-score}, attention and recency are statistics of the cache that record where attention has been placed and how long a token has been present.
Attention is also known to concentrate on tokens that carry little content, because the softmax must assign its full probability mass even when no key is relevant \citep{xiao2024efficient}.
Whether a token is retained therefore need not reflect whether it is needed.
The gate is the only channel trained to score tokens, and therefore the only channel through which the policy can be trained toward a need that neither statistic measures.

The objective of Eq.~\eqref{eq:stage1} does not supply that signal, because its target is the recorded agent turn rather than the reply that the model generates after an eviction.
Section~\ref{sec:an-behavior} shows that this loss tracks the failures of the generated reply poorly.
We therefore obtain the importance of a token from an LLM judge that assesses its effect on the generated reply.

\paragraph{Judged tokens.}
We roll out the trained gate under the eviction policy at budget $M$ and read the retained sets at the step $t^\star$ at which the reply begins.
Writing $z^{(\ell,h)}_j = \mathbf{1}\big[\, j \in \mathcal{K}^{(\ell,h)}_{t^\star} \big]$, the share of layers and heads that retain token $j$ is
\begin{equation}
  \bar z_j = \frac{1}{LH} \sum_{\ell=1}^{L} \sum_{h=1}^{H} z^{(\ell,h)}_j ,
  \label{eq:zbar}
\end{equation}
and the tokens submitted to the judge are
\begin{equation}
  \mathcal{J} = \{\, j \in \mathcal{U}_r \;:\; 0 < \bar z_j < 1 \,\},
  \label{eq:marginal}
\end{equation}
with $\mathcal{U}_r$ the user audio and agent text tokens written in the judged turn $r$, the two types a judge can read as words.
We take these tokens as the eviction boundary of the policy, where the KV heads differ in retaining the token.
Turn-control tokens are excluded because these tokens carry the turn-taking structure rather than the content of the dialogue, which is what the judge assesses.
For $j \in \mathcal{J}$, the scores $s^{(\ell,h)}_j$ fall on both sides of the retention threshold across heads, and since $\log\alpha_j$ enters the score of every head, a perturbation of $\log\alpha_j$ can alter the retention of $j$ at inference.
For a token with $\bar z_j \in \{0, 1\}$ all heads agree, and a verdict on it carries less information about the ranking.

\paragraph{Verdicts.}
Before the judged turn $r$, no token is evicted, and the recorded dialogue fills the Full KV cache.
The eviction policy runs only during turn $r$ and stops at $t^\star$, so any change in the reply is caused by evictions within turn $r$, and every verdict refers to a token that exists in every rollout.
Tokens are grouped into spoken words by their time alignment, and each word $w$ becomes one item.
The judge receives the dialogue, the generated reply and the list of items, and judges for each item whether the reply shows that the item was needed.
The verdict is binary, $y_w = 1$ when the item should have been kept, and every token inherits the verdict of its word, $y_j = y_{w(j)}$ (Appendix~\ref{app:jet-consistency}).
The verdicts are collected once with the gate before tuning and stay fixed while the gate is tuned.

\paragraph{JET objective.}
The gate is tuned on the verdicts with a class-balanced cross-entropy on $\sigma(\log\alpha_j)$ over the set $\mathcal{B}$ of judged tokens in a batch,
\begin{equation}
  \mathcal{L}_{\mathrm{JET}} = -\frac{1}{|\mathcal{B}|} \sum_{j \in \mathcal{B}}
  \omega_{y_j} \Big[\, y_j \log \sigma(\log\alpha_j)
  + (1 - y_j) \log\big(1 - \sigma(\log\alpha_j)\big) \Big],
\end{equation}
where $\omega_c = |\mathcal{B}| / (2\, |\{ j \in \mathcal{B} : y_j = c \}|)$ gives the two verdicts equal total weight in each batch.
The gate is initialized from the gate trained with Eq.~\eqref{eq:stage1}, the backbone is frozen, and each step is the training step of Algorithm~\ref{alg:twopass} with the objective
\begin{equation}
  \mathcal{L} = \mathcal{L}_{\mathrm{LM}} + \lambda\, \mathcal{L}_{0}
              + \eta\, \mathcal{L}_{\mathrm{JET}} .
  \label{eq:total}
\end{equation}
Algorithm~\ref{alg:jet} and Figure~\ref{fig:jet-turns} in Appendix~\ref{app:jet} give the procedure.

\section{Experiments}
\label{sec:exp}

\subsection{Setup}
\label{sec:setup}

\paragraph{Backbones and training.}
We apply DuplexKV to MiniCPM-o 4.5 and Raon-SpeechChat and train the gate jointly with the language model of each backbone on Behavior-SD at $M = 64$ (Appendix~\ref{app:impl}).
Because the next-token loss tracks the reply failures of Section~\ref{sec:an-behavior} poorly, we select $\lambda$ and the inference weights by the judge score on interruption episodes built from the validation split of Behavior-SD (Table~\ref{tab:hparams} in Appendix~\ref{app:impl}).

\paragraph{Evaluation.}
We evaluate on the user interruption task of FDB v1.0, whose 200 episodes each end with the user interrupting the model.
For the ablation we also evaluate on 185 interruption episodes built from the validation split of Behavior-SD (Appendix~\ref{app:eval-data}).
The takeover rate (TOR) is the fraction of episodes in which the model takes the turn, and the judge score is the mean rating of the replies in those episodes, given by an LLM judge with the released prompt (Appendix~\ref{app:protocol}, with the agreement with a second judge in Appendix~\ref{app:judge-agreement}).
Budgets range over $M \in \{32, 64, 128, 256\}$ tokens per KV head, and every token written after the prefix, including chunk markers and turn-control tokens, counts toward $M$.
Differences between two methods are paired over the episodes in which both take the turn, with 95\% bootstrap intervals.

\paragraph{Baselines.}
We compare with the eviction policies of Table~\ref{tab:main}, grouped by the quantity they rank, and list every baseline in Table~\ref{tab:main-full}.
All policies keep the prefix and decide at every step of the stream under the budget accounting of DuplexKV (Appendix~\ref{app:baselines}).
Training-free policies and the Full KV cache run on the released weights of each backbone, learned policies are trained on Behavior-SD~\citep{lee2025behavior}, and DuplexKV runs on the backbone trained jointly with its gate.

\begin{table}[t]
  \centering
  \small
  \setlength{\tabcolsep}{4pt}
  \renewcommand{\arraystretch}{0.9}
  \caption{Comparison with eviction policies on FDB v1.0 user interruption at $M \in \{32, 64\}$, with the judge score averaged over the episodes in which the model takes the turn.}
  \label{tab:main}
  \begin{adjustbox}{max width=\linewidth}
  \begin{tabular}{llcccccccc}
\toprule
 &  & \multicolumn{4}{c}{MiniCPM-o 4.5} & \multicolumn{4}{c}{Raon-SpeechChat} \\
\cmidrule(lr){3-6} \cmidrule(lr){7-10}
 &  & \multicolumn{2}{c}{$M=32$} & \multicolumn{2}{c}{$M=64$} & \multicolumn{2}{c}{$M=32$} & \multicolumn{2}{c}{$M=64$} \\
\cmidrule(lr){3-4} \cmidrule(lr){5-6} \cmidrule(lr){7-8} \cmidrule(lr){9-10}
 & Method & Judge ($\uparrow$) & TOR ($\uparrow$) & Judge ($\uparrow$) & TOR ($\uparrow$) & Judge ($\uparrow$) & TOR ($\uparrow$) & Judge ($\uparrow$) & TOR ($\uparrow$) \\
\midrule
 & Full KV & 4.03 & 0.96 & 4.03 & 0.96 & 4.01 & 0.94 & 4.01 & 0.94 \\
\midrule
\multirow{1}{*}{\textcolor{gray}{\textit{Rec.}}} & StreamingLLM \citep{xiao2024efficient} & 3.19 & \underline{0.99} & 3.71 & \underline{0.99} & 1.17 & 0.33 & 1.61 & 0.48 \\
\midrule
\multirow{3}{*}{\textcolor{gray}{\textit{Attn.}}} & H2O \citep{zhang2023h2o} & 0.43 & 0.95 & 3.84 & 0.96 & 0.88 & 0.89 & 2.10 & \underline{0.98} \\
 & TOVA \citep{oren2024transformers} & 3.36 & 0.97 & 4.25 & 0.95 & 0.45$^\dagger$ & 0.06 & 0.41$^\dagger$ & 0.09 \\
 & SnapKV \citep{li2024snapkv} & 3.74 & \underline{0.99} & 4.08 & 0.97 & 2.00 & 0.56 & 4.10 & 0.83 \\
\midrule
\multirow{1}{*}{\textcolor{gray}{\textit{Alloc.}}} & Ada-KV \citep{feng2025adakv} & 3.77 & 0.96 & 4.20 & 0.98 & 2.27 & 0.47 & \underline{4.13} & 0.80 \\
\midrule
\multirow{2}{*}{\textcolor{gray}{\textit{Key}}} & R-KV \citep{cai2025rkv} & 4.07 & 0.97 & 4.29 & 0.96 & \underline{3.78} & 0.59 & 3.88 & 0.94 \\
 & KeyDiff \citep{park2026keydiff} & 1.22 & 0.88 & 2.52 & 0.96 & 0.44$^\dagger$ & 0.04 & 1.44 & 0.42 \\
\midrule
\multirow{2}{*}{\textcolor{gray}{\textit{Audio}}} & AudioKV \citep{wang2026audiokv} & 4.28 & 0.96 & 4.31 & 0.98 & 2.01 & 0.42 & 4.12 & 0.80 \\
 & VoxZip \citep{jia2026voxzip} & 0.47 & 0.80 & 3.59 & \underline{0.99} & 0.57 & \textbf{0.98} & 1.88 & 0.90 \\
\midrule
\multirow{4}{*}{\textcolor{gray}{\textit{Learned}}} & DMS \citep{ancucki2025inferencetime} & 3.16 & \underline{0.99} & 3.95 & \underline{0.99} & 0.87 & 0.30 & 3.38 & 0.80 \\
 & TrimKV \citep{bui2026cache} & 4.06 & 0.98 & 4.35 & \underline{0.99} & 3.18 & 0.51 & 4.12 & 0.62 \\
 & DuplexKV (Ours) & \underline{4.37} & \textbf{1.00} & \underline{4.39} & \textbf{1.00} & 3.53 & \underline{0.97} & 4.07 & \underline{0.98} \\
 & DuplexKV + JET (Ours) & \textbf{4.46} & \textbf{1.00} & \textbf{4.44} & \textbf{1.00} & \textbf{3.90} & \textbf{0.98} & \textbf{4.27} & \textbf{0.99} \\
\bottomrule
\end{tabular}
  \end{adjustbox}
  \par\vspace{2pt}
  {\raggedright\scriptsize Bold and underline mark the highest and second highest value in each column. $^\dagger$ Fewer than 30 episodes with TOR $= 1$.\par}
  \vspace{-1em}
\end{table}

\begin{figure}[t]
  \centering
  \begin{minipage}[b]{0.49\linewidth}\centering\includegraphics[width=\linewidth]{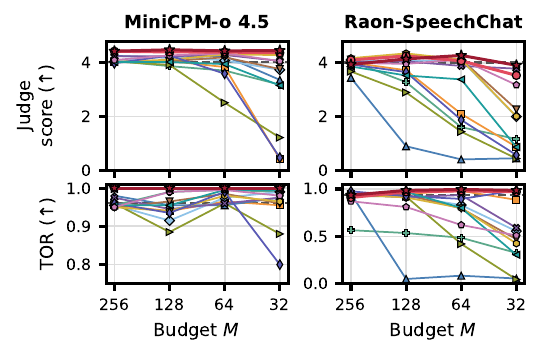}\end{minipage}\hfill
  \begin{minipage}[b]{0.49\linewidth}\centering\includegraphics[width=\linewidth]{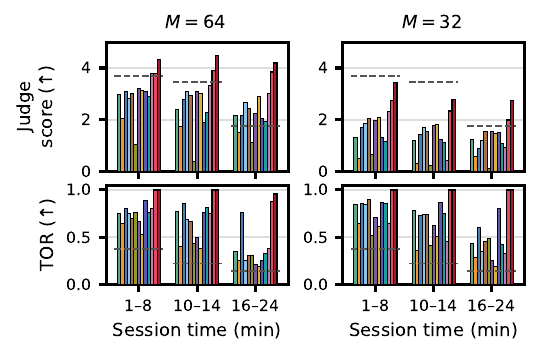}\end{minipage}
  \par\vspace{-8pt}
  \includegraphics[width=0.95\linewidth]{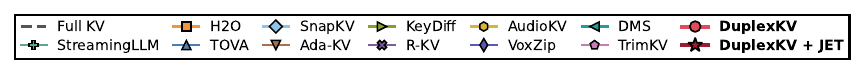}
  \par\vspace{-8pt}
  \begin{minipage}[t]{0.49\linewidth}
    \caption{Comparison with eviction policies across budgets on FDB v1.0 user interruption.}
    \label{fig:main}
  \end{minipage}\hfill
  \begin{minipage}[t]{0.49\linewidth}
    \caption{Comparison with eviction policies over otoSpeech sessions with MiniCPM-o 4.5.}
    \label{fig:long}
  \end{minipage}
  \vspace{-1em}
\end{figure}

\subsection{Comparison with eviction policies across budgets}
\label{sec:main-results}

On MiniCPM-o 4.5, DuplexKV attains the highest judge score among the baselines at $M = 32$, $64$, $128$ and $256$, while taking the turn in every episode, and JET raises it further at $M=32$ and $M=64$.
On Raon-SpeechChat, where audio fills 90.4\% of the cache, the baselines that keep a high judge score at $M=32$ do so on a subset of the episodes, as R-KV takes the turn in 59\% of the episodes.
DuplexKV + JET takes the turn in 98\% with the highest judge score at both budgets.

Setting $w_g = 0$ in Eq.~\eqref{eq:infer-score} while keeping $w_a$ and $w_d$ on the same jointly trained backbone lowers the judge score of DuplexKV in all eight combinations of backbone, evaluation set and $M \in \{32, 64\}$ (Appendix~\ref{app:abl-gate}).
The decrease is largest on Raon-SpeechChat at $M=32$, 0.80 on Behavior-SD and 0.94 on FDB v1.0, so a ranking by attention and recency does not reproduce the ranking of DuplexKV at small budgets.
Run on the jointly trained backbone of DuplexKV, four baselines of Table~\ref{tab:main}, StreamingLLM, SnapKV, R-KV and AudioKV, stay below DuplexKV + JET at $M = 32$ and $64$ on both backbones, most clearly on Raon-SpeechChat (Table~\ref{tab:ft-baselines} in Appendix~\ref{app:baselines}).
To separate the effect of adapting the backbone from that of the gate, we also compare DuplexKV + JET with eviction policies on a backbone fine-tuned with the same data and recipe and the gate removed (Appendix~\ref{app:fullkv-ft}).
DuplexKV + JET attains a higher judge score than every policy on this backbone at every budget we evaluate, so it keeps a margin beyond the adaptation of the backbone (Figure~\ref{fig:fullkv-ft}).

\subsection{Tuning the gate on judge verdicts}
\label{sec:exp-jet}

We collect verdicts from Qwen3.8-27B on 1,000 Behavior-SD training dialogues per backbone rolled out at $M=32$, and train the gate on them with the backbone frozen (Appendix~\ref{app:jet}).
JET raises the judge score at $M \in \{32, 64\}$ on both backbones (Table~\ref{tab:main}), most on Raon-SpeechChat at $M=32$, from 3.53 to 3.90.

On Raon-SpeechChat, JET lowers the share of KV heads that retain the agent's own earlier content words at the reply step from 7.8\% to 3.5\% at $M=32$, and the replies whose score JET raises contain a word of the request more often, 14\% against 6\%, and reuse a content word of the earlier topic less often, 19\% against 47\% (Figure~\ref{fig:jet-example} in Appendix~\ref{app:jet-words}).

\subsection{Eviction over long sessions}
\label{sec:long}

\paragraph{Response quality.}
The episodes of FDB v1.0 last under a minute, so we evaluate on the 58 task-oriented dialogues of otoSpeech \citep{otospeech_full_duplex_task_oriented_20h}, whose sessions last up to 24 minutes.
Raon-SpeechChat takes almost no turn in these sessions from 4 minutes on even with the Full KV cache (Appendix~\ref{app:eval-data}), so we compare eviction policies on MiniCPM-o 4.5.
At each of nine session times from 1 to 24 minutes, the model receives 30 recorded dialogues up to a turn boundary and generates the next 30\,s, and the reply is scored as in FDB v1.0, with the nine session times grouped into three ranges in Figure~\ref{fig:long} (Figure~\ref{fig:long-depth} in Appendix~\ref{app:eval-data} shows each session time).

At $M=64$ the judge score of DuplexKV stays between 3.79 and 3.89 across session time, while the highest baseline falls from 3.78 to 3.00, so the gap grows from 0.01 to 0.85 as the recorded history lengthens.
At $M=32$ DuplexKV takes every turn, whereas the baselines take 19 to 80\% of the turns after 16 minutes.
With JET, the judge score at $M=64$ rises to between 4.19 and 4.48 across the three ranges of session time, above the Full KV cache with the released weights in each.

\paragraph{Inference cost.}
The Full KV cache grows with session time, whereas real-time deployment requires the latency per step to stay within the frame budget, 80\,ms per frame on Raon-SpeechChat and 1\,s per chunk on MiniCPM-o 4.5.
To test real-time operation, we run five 20-minute otoSpeech sessions per backbone, one session per H200 GPU, with the Full KV cache and with DuplexKV, H2O and StreamingLLM at $M=64$ (Appendix~\ref{app:cost}).
With the Full KV cache and the released inference code, the median latency per step of Raon-SpeechChat exceeds the frame budget from minute 10, so the model no longer keeps up with the incoming audio, and median VRAM growth since minute 1 reaches 10.3\,GB on Raon-SpeechChat and 3.5\,GB on MiniCPM-o 4.5 by minute 20.
DuplexKV, H2O and StreamingLLM at $M=64$ run at nearly the same latency on both backbones with VRAM growth of at most 0.042\,GB relative to minute 1, so the bounded caches differ in what they keep rather than in cost.

\section{Conclusion}

A full-duplex model writes to its cache even in silence, so a bounded cache is what allows long sessions and many concurrent users.
Our analysis shows that the tokens worth keeping in this cache are set by their content and stream, and that a wrong eviction shows more in the reply the model generates than in the likelihood of a given reply.
DuplexKV learns what to keep under the inference budget, JET brings a judgment of the generated reply into training, and extending this judged signal to the timing of backchannels and turn transitions is left to future work.

\section*{Ethics statement}

The training data, Behavior-SD, and the user interruption episodes of FDB v1.0 are spoken dialogues synthesized with text-to-speech.
The long sessions of Section~\ref{sec:long} come from otoSpeech, and the pause handling and turn-taking tasks of Appendix~\ref{app:fdb-tasks} use CANDOR, both released corpora of recorded conversations.
We use these corpora only for evaluation and collect no new recordings of human participants.
The method reduces the memory that a full-duplex model needs to serve long sessions and many concurrent users, and it introduces no capability beyond that of the backbone it is applied to.
Eviction can change what a model remembers of a conversation, and a deployment that relies on the retained context should be evaluated on its own data.

\section*{Reproducibility statement}

Appendix~\ref{app:data} describes the training data and the construction of both evaluation sets, and Appendix~\ref{app:protocol} gives the evaluation protocol, including the judge prompt, the judge model and the statistics.
Appendix~\ref{app:impl} lists every training and inference setting, Algorithm~\ref{alg:twopass} and Algorithm~\ref{alg:inference} give the training step and the inference procedure, and Appendix~\ref{app:memory} derives the memory figures from the model configurations.
The code is available at \url{https://github.com/jungwon-choi/DuplexKV}.

\section*{AI use statement}

We use an LLM judge to rate the replies in every evaluation (Appendix~\ref{app:protocol}) and to produce the verdicts on which JET trains the gate (Section~\ref{sec:jet}).
LLMs also assist with code, experiments and writing.

\section*{Licenses}

MiniCPM-o 4.5 is released under the Apache 2.0 license, and Raon-SpeechChat and Full-Duplex-Bench under CC BY-NC 4.0.
The synthetic subsets of Full-Duplex-Bench are released under MIT, and its CANDOR subsets under the CANDOR Corpus License.
Behavior-SD, otoSpeech and Parakeet-TDT-0.6B-v2, the speech recognizer of Full-Duplex-Bench, are released under CC BY 4.0.
Qwen3.8-27B, the JET judge, is released under Apache 2.0 and Silero VAD under MIT.
We use them for non-commercial research in accordance with these licenses.

\section*{Acknowledgments}
This work was supported by Institute of Information \& communications Technology Planning \& Evaluation (IITP) grant funded by the Korea government (MSIT) (No.~RS-2019-II190075, Artificial Intelligence Graduate School Program (KAIST)).

\clearpage
\bibliography{iclr2027_conference}

\begin{thebibliography}{66}
\providecommand{\natexlab}[1]{#1}
\providecommand{\url}[1]{\texttt{#1}}
\expandafter\ifx\csname urlstyle\endcsname\relax
  \providecommand{\doi}[1]{doi: #1}\else
  \providecommand{\doi}{doi: \begingroup \urlstyle{rm}\Url}\fi

\bibitem[Ahn et~al.(2026)Ahn, Seong, Kedia, Kim, Jang, Lee, and Jeon]{ahn2026lookaheadkv}
Jinwoo Ahn, Ingyu Seong, Akhil Kedia, Junhan Kim, Hyemi Jang, Kangwook Lee, and Yongkweon Jeon.
\newblock Lookahead{KV}: Fast and accurate {KV} cache eviction by glimpsing into the future without generation.
\newblock In \emph{International Conference on Learning Representations}, 2026.
\newblock URL \url{https://openreview.net/forum?id=RVLMGPXt2i}.

\bibitem[Althoubi(2026)]{althoubi2026distillcache}
Asaad Althoubi.
\newblock Distill{C}ache: {KL}-guided adaptive {KV}-cache eviction for memory-efficient {LLM} inference.
\newblock \emph{arXiv preprint arXiv:2608.08878}, 2026.

\bibitem[Bui et~al.(2026{\natexlab{a}})Bui, Nguyen, Cohan, and Ying]{bui2026make}
Ngoc Bui, Hieu~Trung Nguyen, Arman Cohan, and Rex Ying.
\newblock Make each token count: Towards improving long-context performance with {KV} cache eviction.
\newblock \emph{arXiv preprint arXiv:2605.09649}, 2026{\natexlab{a}}.

\bibitem[Bui et~al.(2026{\natexlab{b}})Bui, Sharma, Lamba, Mishra, and Ying]{bui2026cache}
Ngoc Bui, Shubham Sharma, Simran Lamba, Saumitra Mishra, and Rex Ying.
\newblock Cache what lasts: Token retention for memory-bounded {KV} cache in {LLM}s.
\newblock In \emph{International Conference on Learning Representations}, volume 2026, pp.\  120316--120342, 2026{\natexlab{b}}.

\bibitem[Cai et~al.(2025{\natexlab{a}})Cai, Xiao, Sun, Luo, Zhang, Wan, Li, Zhou, Chang, Gu, Dong, Anandkumar, Asi, and Hu]{cai2025rkv}
Zefan Cai, Wen Xiao, Hanshi Sun, Cheng Luo, Yikai Zhang, Ke~Wan, Yucheng Li, Yeyang Zhou, Li-Wen Chang, Jiuxiang Gu, Zhen Dong, Anima Anandkumar, Abedelkadir Asi, and Junjie Hu.
\newblock R-{KV}: Redundancy-aware {KV} cache compression for reasoning models.
\newblock In \emph{Advances in Neural Information Processing Systems}, 2025{\natexlab{a}}.
\newblock URL \url{https://openreview.net/forum?id=2jwAjomEDB}.

\bibitem[Cai et~al.(2025{\natexlab{b}})Cai, Zhang, Gao, Liu, Li, Liu, Lu, Xiong, Dong, Hu, and Xiao]{cai2025pyramidkv}
Zefan Cai, Yichi Zhang, Bofei Gao, Yuliang Liu, Yucheng Li, Tianyu Liu, Keming Lu, Wayne Xiong, Yue Dong, Junjie Hu, and Wen Xiao.
\newblock Pyramid{KV}: Dynamic {KV} cache compression based on pyramidal information funneling.
\newblock In \emph{Second Conference on Language Modeling}, 2025{\natexlab{b}}.
\newblock URL \url{https://openreview.net/forum?id=ayi7qezU87}.

\bibitem[Chen et~al.(2024)Chen, Zhao, Liu, Bai, Lin, Zhou, and Chang]{chen2024image}
Liang Chen, Haozhe Zhao, Tianyu Liu, Shuai Bai, Junyang Lin, Chang Zhou, and Baobao Chang.
\newblock An image is worth 1/2 tokens after layer 2: Plug-and-play inference acceleration for large vision-language models.
\newblock In \emph{European Conference on Computer Vision}, pp.\  19--35. Springer, 2024.

\bibitem[Chen et~al.(2025)Chen, Chen, Chen, Chen, Chen, Deng, Du, Gao, Gao, Gao, et~al.]{chen2025minmo}
Qian Chen, Yafeng Chen, Yanni Chen, Mengzhe Chen, Yingda Chen, Chong Deng, Zhihao Du, Ruize Gao, Changfeng Gao, Zhifu Gao, et~al.
\newblock {MinMo}: A multimodal large language model for seamless voice interaction.
\newblock \emph{arXiv preprint arXiv:2501.06282}, 2025.

\bibitem[Chen \& Yu(2025)Chen and Yu]{chen2025turn}
Yuxuan Chen and Haoyuan Yu.
\newblock From turn-taking to synchronous dialogue: A survey of full-duplex spoken language models.
\newblock \emph{arXiv preprint arXiv:2509.14515}, 2025.

\bibitem[Cui et~al.(2026)Cui, Xu, Wang, Yu, Sun, Xu, Wang, He, Ma, Cai, et~al.]{cui2026minicpm}
Junbo Cui, Bokai Xu, Chongyi Wang, Tianyu Yu, Weiyue Sun, Yingjing Xu, Tianran Wang, Zhihui He, Wenshuo Ma, Tianchi Cai, et~al.
\newblock Mini{CPM}-o 4.5: Towards real-time full-duplex omni-modal interaction.
\newblock \emph{arXiv preprint arXiv:2604.27393}, 2026.

\bibitem[D{\'e}fossez et~al.(2024)D{\'e}fossez, Mazar{\'e}, Orsini, Royer, P{\'e}rez, J{\'e}gou, Grave, and Zeghidour]{defossez2024moshi}
Alexandre D{\'e}fossez, Laurent Mazar{\'e}, Manu Orsini, Am{\'e}lie Royer, Patrick P{\'e}rez, Herv{\'e} J{\'e}gou, Edouard Grave, and Neil Zeghidour.
\newblock Moshi: a speech-text foundation model for real-time dialogue.
\newblock \emph{arXiv preprint arXiv:2410.00037}, 2024.

\bibitem[Devoto et~al.(2025)Devoto, Jeblick, and J{\'e}gou]{devoto2025expected}
Alessio Devoto, Maximilian Jeblick, and Simon J{\'e}gou.
\newblock Expected attention: {KV} cache compression by estimating attention from future queries distribution.
\newblock \emph{arXiv preprint arXiv:2510.00636}, 2025.

\bibitem[Dong et~al.(2026)Dong, Liu, Li, Chen, Peng, Wang, and Zhao]{dong2026foresightkv}
Zican Dong, Peiyu Liu, Junyi Li, Zhipeng Chen, Han Peng, Shuo Wang, and Xin Zhao.
\newblock Foresight{KV}: Optimizing {KV} cache eviction for reasoning models by learning long-term contribution.
\newblock In \emph{Forty-third International Conference on Machine Learning}, 2026.
\newblock URL \url{https://openreview.net/forum?id=znV8JHv8b8}.

\bibitem[Feng et~al.(2025)Feng, Lv, Cao, Xie, and Zhou]{feng2025adakv}
Yuan Feng, Junlin Lv, Yukun Cao, Xike Xie, and S~Kevin Zhou.
\newblock Ada-{KV}: Optimizing {KV} cache eviction by adaptive budget allocation for efficient {LLM} inference.
\newblock In \emph{Advances in Neural Information Processing Systems}, 2025.
\newblock URL \url{https://openreview.net/forum?id=tcisuhGsQZ}.

\bibitem[Feng et~al.(2026{\natexlab{a}})Feng, Guo, Lv, Zhou, and Xie]{feng2026defensivekv}
Yuan Feng, Haoyu Guo, Junlin Lv, S~Kevin Zhou, and Xike Xie.
\newblock Defensive{KV}: Taming the fragility of {KV} cache eviction in {LLM} inference.
\newblock In \emph{International Conference on Learning Representations}, 2026{\natexlab{a}}.
\newblock URL \url{https://openreview.net/forum?id=nJgS06sX3O}.

\bibitem[Feng et~al.(2026{\natexlab{b}})Feng, Lv, Guo, Cao, Zhou, and Xie]{feng2026criticalkv}
Yuan Feng, Junlin Lv, Haoyu Guo, Yukun Cao, S~Kevin Zhou, and Xike Xie.
\newblock Critical{KV}: Optimizing {KV} cache eviction from an output perturbation perspective.
\newblock In \emph{Proceedings of the 43rd International Conference on Machine Learning}, 2026{\natexlab{b}}.
\newblock URL \url{https://openreview.net/forum?id=vMwlcLyI4b}.

\bibitem[Filippova et~al.(2026)Filippova, Grangier, Cuturi, and Monteiro]{filippova2026stochastic}
Anastasiia Filippova, David Grangier, Marco Cuturi, and Joao Monteiro.
\newblock Stochastic {KV} routing: Enabling adaptive depth-wise cache sharing.
\newblock \emph{arXiv preprint arXiv:2604.22782}, 2026.

\bibitem[Fu et~al.(2025)Fu, Lin, Wang, Zhang, Shen, Liu, Cao, Long, Gao, Li, Ma, Zheng, Ji, Sun, Shan, and He]{fu2025vita}
Chaoyou Fu, Haojia Lin, Xiong Wang, YiFan Zhang, Yunhang Shen, Xiaoyu Liu, Haoyu Cao, Zuwei Long, Heting Gao, Ke~Li, Long Ma, Xiawu Zheng, Rongrong Ji, Xing Sun, Caifeng Shan, and Ran He.
\newblock {VITA}-1.5: Towards {GPT}-4o level real-time vision and speech interaction.
\newblock In \emph{Advances in Neural Information Processing Systems}, 2025.
\newblock URL \url{https://openreview.net/forum?id=8PUzLga3lU}.

\bibitem[Garcia(2026)]{garcia2026protection}
Gabriel Garcia.
\newblock Protection is (nearly) all you need: Structural protection dominates scoring in globally capped {KV} eviction.
\newblock \emph{arXiv preprint arXiv:2605.18053}, 2026.

\bibitem[{Google}(2026)]{google2026liveapi}
{Google}.
\newblock Live {API} best practices, {G}emini {API}.
\newblock \url{https://ai.google.dev/gemini-api/docs/live-api/best-practices}, 2026.
\newblock Accessed 2026-09-23.

\bibitem[Hauzenberger et~al.(2026)Hauzenberger, Schmidinger, Hartl, Stap, Schmied, B{\"o}ck, Klambauer, and Hochreiter]{hauzenberger2026kvpop}
Lukas Hauzenberger, Niklas Schmidinger, Anamaria-Roberta Hartl, David Stap, Thomas Schmied, Sebastian B{\"o}ck, G{\"u}nter Klambauer, and Sepp Hochreiter.
\newblock K{V}pop--{K}ey-{V}alue cache compression with predictive online pruning.
\newblock \emph{arXiv preprint arXiv:2607.05061}, 2026.

\bibitem[Huang et~al.(2024)Huang, Yuan, Han, Xiao, and Liu]{huang2024locret}
Yuxiang Huang, Binhang Yuan, Xu~Han, Chaojun Xiao, and Zhiyuan Liu.
\newblock Locret: Enhancing eviction in long-context {LLM} inference with trained retaining heads on consumer-grade devices.
\newblock \emph{arXiv preprint arXiv:2410.01805}, 2024.

\bibitem[Jia et~al.(2026)Jia, Fu, Cheng, Feng, Li, Chen, Li, Zhao, and Jin]{jia2026voxzip}
Wenxu Jia, Dongjie Fu, Xize Cheng, Fangming Feng, Linjun Li, Wenshi Chen, Yingming Li, Zhou Zhao, and Tao Jin.
\newblock Vox{Z}ip: Semantic-anchored temporal {KV} cache compression for long-context audio inference.
\newblock \emph{arXiv preprint arXiv:2608.08569}, 2026.

\bibitem[Jiang et~al.(2026)Jiang, Sanabria, Deshmukh, Veluri, Williams, Suen, Lee, Choi, Umeki, Kubo, et~al.]{jiang2026turnbench}
Freeman Jiang, Ramon Sanabria, Soham Deshmukh, Bandhav Veluri, Simon Michael~Vuch Williams, Elliott~K Suen, Garreth Lee, Kevin~Yoonho Choi, Takuya Umeki, Riku Kubo, et~al.
\newblock Turn{B}ench: A multi-domain benchmark for turn-taking dynamics in spoken dialogue.
\newblock \emph{arXiv preprint arXiv:2608.25218}, 2026.

\bibitem[Kim et~al.(2026)Kim, Choi, Kim, Lee, Ewer, Kim, Kim, Kim, Kim, Park, et~al.]{kim2026raon}
Beomsoo Kim, Changho Choi, Dohyun Kim, Dongki Lee, Ethan Ewer, Eunchong Kim, Gyeongman Kim, Haechan Kim, Hyeonghwan Kim, Inkyu Park, et~al.
\newblock Raon-{S}peech technical report.
\newblock \emph{arXiv preprint arXiv:2605.23912}, 2026.

\bibitem[{\L}a{\'n}cucki et~al.(2025){\L}a{\'n}cucki, Staniszewski, Nawrot, and Ponti]{ancucki2025inferencetime}
Adrian {\L}a{\'n}cucki, Konrad Staniszewski, Piotr Nawrot, and Edoardo Ponti.
\newblock Inference-time hyper-scaling with {KV} cache compression.
\newblock In \emph{Advances in Neural Information Processing Systems}, 2025.
\newblock URL \url{https://openreview.net/forum?id=8ZiElzQxf1}.

\bibitem[Lee et~al.(2024)Lee, Phatale, Mansoor, Mesnard, Ferret, Lu, Bishop, Hall, Carbune, Rastogi, and Prakash]{lee2024rlaif}
Harrison Lee, Samrat Phatale, Hassan Mansoor, Thomas Mesnard, Johan Ferret, Kellie Lu, Colton Bishop, Ethan Hall, Victor Carbune, Abhinav Rastogi, and Sushant Prakash.
\newblock {RLAIF} vs. {RLHF}: scaling reinforcement learning from human feedback with {AI} feedback.
\newblock In \emph{Proceedings of the 41st International Conference on Machine Learning}, ICML'24, 2024.

\bibitem[Lee et~al.(2025)Lee, Kim, and Kim]{lee2025behavior}
Sehun Lee, Kang-wook Kim, and Gunhee Kim.
\newblock Behavior-{SD}: Behaviorally aware spoken dialogue generation with large language models.
\newblock In \emph{Proceedings of the 2025 Conference of the Nations of the Americas Chapter of the Association for Computational Linguistics: Human Language Technologies (Volume 1: Long Papers)}, pp.\  9574--9593, 2025.

\bibitem[Li et~al.(2024)Li, Huang, Yang, Venkitesh, Locatelli, Ye, Cai, Lewis, and Chen]{li2024snapkv}
Yuhong Li, Yingbing Huang, Bowen Yang, Bharat Venkitesh, Acyr Locatelli, Hanchen Ye, Tianle Cai, Patrick Lewis, and Deming Chen.
\newblock Snap{KV}: L{LM} knows what you are looking for before generation.
\newblock In \emph{Advances in Neural Information Processing Systems}, volume~37, pp.\  22947--22970, 2024.

\bibitem[Lin et~al.(2025)Lin, Lian, Li, Wang, Anumanchipalli, Liu, and Lee]{lin2025fullv1}
Guan-Ting Lin, Jiachen Lian, Tingle Li, Qirui Wang, Gopala Anumanchipalli, Alexander~H Liu, and Hung-yi Lee.
\newblock Full-{D}uplex-{B}ench: A benchmark to evaluate full-duplex spoken dialogue models on turn-taking capabilities.
\newblock In \emph{2025 IEEE Automatic Speech Recognition and Understanding Workshop (ASRU)}, pp.\  1--8. IEEE, 2025.

\bibitem[Lin et~al.(2026{\natexlab{a}})Lin, Chen, Chen, and Lee]{lin2026fullv3}
Guan-Ting Lin, Chen Chen, Zhehuai Chen, and Hung-yi Lee.
\newblock Full-{D}uplex-{B}ench-v3: Benchmarking tool use for full-duplex voice agents under real-world disfluency.
\newblock \emph{arXiv preprint arXiv:2604.04847}, 2026{\natexlab{a}}.

\bibitem[Lin et~al.(2026{\natexlab{b}})Lin, Kuan, Shi, Chang, Arora, Watanabe, and Lee]{lin2026fullv2}
Guan-Ting Lin, Shih-Yun~Shan Kuan, Jiatong Shi, Kai-Wei Chang, Siddhant Arora, Shinji Watanabe, and Hung-yi Lee.
\newblock Full-{D}uplex-{B}ench-v2: A multi-turn evaluation framework for duplex dialogue systems with an automated examiner.
\newblock In \emph{Proceedings of the 64th Annual Meeting of the Association for Computational Linguistics (Volume 2: Short Papers)}, pp.\  27--36, 2026{\natexlab{b}}.

\bibitem[Lin et~al.(2026{\natexlab{c}})Lin, Kuan, Wang, Lian, Li, Watanabe, and Lee]{lin2026fullv15}
Guan-Ting Lin, Shih-Yun~Shan Kuan, Qirui Wang, Jiachen Lian, Tingle Li, Shinji Watanabe, and Hung-yi Lee.
\newblock Full-{D}uplex-{B}ench v1.5: Evaluating overlap handling for full-duplex speech models.
\newblock In \emph{ICASSP 2026 IEEE International Conference on Acoustics, Speech and Signal Processing (ICASSP)}, pp.\  19447--19451. IEEE, 2026{\natexlab{c}}.

\bibitem[Liu et~al.(2026)Liu, Ehrenberg, Lo, Sun, Lample, Delignon, Chandu, von Platen, Muddireddy, Arora, et~al.]{liu2026voxtral}
Alexander~H Liu, Andy Ehrenberg, Andy Lo, Chen-Yo Sun, Guillaume Lample, Jean-Malo Delignon, Khyathi~Raghavi Chandu, Patrick von Platen, Pavankumar~Reddy Muddireddy, Rohin Arora, et~al.
\newblock Voxtral realtime.
\newblock \emph{arXiv preprint arXiv:2602.11298}, 2026.

\bibitem[Liu et~al.(2025)Liu, Tang, Dong, Li, Liu, Li, Hu, and Chu]{liu2025chunkkv}
Xiang Liu, Zhenheng Tang, Peijie Dong, Zeyu Li, Yue Liu, Bo~Li, Xuming Hu, and Xiaowen Chu.
\newblock Chunk{KV}: Semantic-preserving {KV} cache compression for efficient long-context {LLM} inference.
\newblock In \emph{Advances in Neural Information Processing Systems}, 2025.
\newblock URL \url{https://openreview.net/forum?id=20JDhbJqn3}.

\bibitem[Liu et~al.(2023)Liu, Desai, Liao, Wang, Xie, Xu, Kyrillidis, and Shrivastava]{liu2023scissorhands}
Zichang Liu, Aditya Desai, Fangshuo Liao, Weitao Wang, Victor Xie, Zhaozhuo Xu, Anastasios Kyrillidis, and Anshumali Shrivastava.
\newblock Scissorhands: Exploiting the persistence of importance hypothesis for {LLM} {KV} cache compression at test time.
\newblock \emph{Advances in Neural Information Processing Systems}, 36:\penalty0 52342--52364, 2023.

\bibitem[Liu et~al.(2024)Liu, Yuan, Jin, Zhong, Xu, Braverman, Chen, and Hu]{liu2024kivi}
Zirui Liu, Jiayi Yuan, Hongye Jin, Shaochen Zhong, Zhaozhuo Xu, Vladimir Braverman, Beidi Chen, and Xia Hu.
\newblock {KIVI}: A tuning-free asymmetric 2bit quantization for {KV} cache.
\newblock In Ruslan Salakhutdinov, Zico Kolter, Katherine Heller, Adrian Weller, Nuria Oliver, Jonathan Scarlett, and Felix Berkenkamp (eds.), \emph{Proceedings of the 41st International Conference on Machine Learning}, volume 235 of \emph{Proceedings of Machine Learning Research}, pp.\  32332--32344. PMLR, 21--27 Jul 2024.
\newblock URL \url{https://proceedings.mlr.press/v235/liu24bz.html}.

\bibitem[Louizos et~al.(2018)Louizos, Welling, and Kingma]{louizos2018learning}
Christos Louizos, Max Welling, and Diederik~P. Kingma.
\newblock Learning sparse neural networks through {$L_0$} regularization.
\newblock In \emph{International Conference on Learning Representations}, 2018.
\newblock URL \url{https://openreview.net/forum?id=H1Y8hhg0b}.

\bibitem[Nawrot et~al.(2024)Nawrot, {\L}a\'{n}cucki, Chochowski, Tarjan, and Ponti]{nawrot2024dynamic}
Piotr Nawrot, Adrian {\L}a\'{n}cucki, Marcin Chochowski, David Tarjan, and Edoardo Ponti.
\newblock Dynamic memory compression: Retrofitting {LLM}s for accelerated inference.
\newblock In Ruslan Salakhutdinov, Zico Kolter, Katherine Heller, Adrian Weller, Nuria Oliver, Jonathan Scarlett, and Felix Berkenkamp (eds.), \emph{Proceedings of the 41st International Conference on Machine Learning}, volume 235 of \emph{Proceedings of Machine Learning Research}, pp.\  37396--37412. PMLR, 21--27 Jul 2024.
\newblock URL \url{https://proceedings.mlr.press/v235/nawrot24a.html}.

\bibitem[Nguyen et~al.(2023)Nguyen, Kharitonov, Copet, Adi, Hsu, Elkahky, Tomasello, Algayres, Sagot, Mohamed, et~al.]{nguyen2023generative}
Tu~Anh Nguyen, Eugene Kharitonov, Jade Copet, Yossi Adi, Wei-Ning Hsu, Ali Elkahky, Paden Tomasello, Robin Algayres, Benoît Sagot, Abdelrahman Mohamed, et~al.
\newblock Generative spoken dialogue language modeling.
\newblock \emph{Transactions of the Association for Computational Linguistics}, 11:\penalty0 250--266, 2023.

\bibitem[{OpenAI}(2025)]{openai2025realtime}
{OpenAI}.
\newblock Developer notes on the {Realtime API}.
\newblock \url{https://developers.openai.com/blog/realtime-api}, 2025.
\newblock Accessed 2026-09-23.

\bibitem[Oren et~al.(2024)Oren, Hassid, Yarden, Adi, and Schwartz]{oren2024transformers}
Matanel Oren, Michael Hassid, Nir Yarden, Yossi Adi, and Roy Schwartz.
\newblock Transformers are multi-state {RNN}s.
\newblock In \emph{Proceedings of the 2024 Conference on Empirical Methods in Natural Language Processing}, pp.\  18724--18741, 2024.

\bibitem[{oto.earth}(2026)]{otospeech_full_duplex_task_oriented_20h}
{oto.earth}.
\newblock {otoSpeech}-full-duplex-task-oriented-20h: Full-duplex task-oriented conversations.
\newblock \url{https://huggingface.co/datasets/otoearth/otoSpeech-full-duplex-task-oriented-20h}, 2026.
\newblock License: CC BY 4.0.

\bibitem[Packer et~al.(2023)Packer, Wooders, Lin, Fang, Patil, Stoica, and Gonzalez]{packer2023memgpt}
Charles Packer, Sarah Wooders, Kevin Lin, Vivian Fang, Shishir~G Patil, Ion Stoica, and Joseph~E Gonzalez.
\newblock Mem{GPT}: Towards {LLM}s as operating systems.
\newblock \emph{arXiv preprint arXiv:2310.08560}, 2023.

\bibitem[Park et~al.(2023)Park, O'Brien, Cai, Morris, Liang, and Bernstein]{park2023generative}
Joon~Sung Park, Joseph O'Brien, Carrie~Jun Cai, Meredith~Ringel Morris, Percy Liang, and Michael~S Bernstein.
\newblock Generative agents: Interactive simulacra of human behavior.
\newblock In \emph{Proceedings of the 36th Annual {ACM} Symposium on User Interface Software and Technology}, pp.\  1--22, 2023.

\bibitem[Park et~al.(2025)Park, Jones, Morse, Goel, Lee, and Lott]{park2026keydiff}
Junyoung Park, Dalton Jones, Matthew Morse, Raghavv Goel, Mingu Lee, and Christopher Lott.
\newblock Key{D}iff: Key similarity-based {KV} cache eviction for long-context {LLM} inference in resource-constrained environments.
\newblock \emph{Advances in Neural Information Processing Systems}, 38:\penalty0 5983--6019, 2025.

\bibitem[Peng et~al.(2025)Peng, Chao, Ng, Ma, Ni, Ma, and Chng]{peng2025fd}
Yizhou Peng, Yi-Wen Chao, Dianwen Ng, Yukun Ma, Chongjia Ni, Bin Ma, and Eng~Siong Chng.
\newblock {FD-Bench: A Full-Duplex Benchmarking Pipeline Designed for Full Duplex Spoken Dialogue Systems}.
\newblock In \emph{{Interspeech 2025}}, pp.\  176--180, 2025.
\newblock \doi{10.21437/Interspeech.2025-739}.

\bibitem[Qin et~al.(2025)Qin, Cao, Lin, Hu, Fan, Cheng, Lin, and Li]{qin2025cake}
Ziran Qin, Yuchen Cao, Mingbao Lin, Wen Hu, Shixuan Fan, Ke~Cheng, Weiyao Lin, and Jianguo Li.
\newblock {CAKE}: Cascading and adaptive {KV} cache eviction with layer preferences.
\newblock In \emph{International Conference on Learning Representations}, volume 2025, pp.\  89945--89977, 2025.

\bibitem[Reece et~al.(2023)Reece, Cooney, Bull, Chung, Dawson, Fitzpatrick, Glazer, Knox, Liebscher, and Marin]{reece2023candor}
Andrew Reece, Gus Cooney, Peter Bull, Christine Chung, Bryn Dawson, Casey Fitzpatrick, Tamara Glazer, Dean Knox, Alex Liebscher, and Sebastian Marin.
\newblock The {CANDOR} corpus: Insights from a large multimodal dataset of naturalistic conversation.
\newblock \emph{Science advances}, 9\penalty0 (13):\penalty0 eadf3197, 2023.

\bibitem[Roy et~al.(2026)Roy, Raiman, Lee, Ene, Kirby, Kim, Kim, and Catanzaro]{roy2026personaplex}
Rajarshi Roy, Jonathan Raiman, Sang-gil Lee, Teodor-Dumitru Ene, Robert Kirby, Sungwon Kim, Jaehyeon Kim, and Bryan Catanzaro.
\newblock Persona{P}lex: Voice and role control for full duplex conversational speech models.
\newblock In \emph{ICASSP 2026 IEEE International Conference on Acoustics, Speech and Signal Processing (ICASSP)}, pp.\  16137--16141. IEEE, 2026.

\bibitem[Song et~al.(2026)Song, Zhou, Qu, Li, Wu, Xue, Zhao, Wei, Lu, and Na]{Song_2026_CVPR}
Jiafei Song, Fengwei Zhou, Jin Qu, Wenjin~Jason Li, Tong Wu, Gengjian Xue, Zhikang Zhao, Daomin Wei, Yichao Lu, and Bailin Na.
\newblock Evo{C}omp: Learning visual token compression for multimodal large language models via semantic-guided evolutionary labeling.
\newblock In \emph{Proceedings of the IEEE/CVF Conference on Computer Vision and Pattern Recognition (CVPR)}, pp.\  3532--3542, June 2026.

\bibitem[Tian et~al.(2026)Tian, Wang, Peng, Yuan, Wang, Yi, Liu, Cui, and Yang]{tian2026keepkv}
Yuxuan Tian, Zihan Wang, Yebo Peng, Aomufei Yuan, Zhiming Wang, Bairen Yi, Xin Liu, Yong Cui, and Tong Yang.
\newblock Keep{KV}: Achieving periodic lossless {KV} cache compression for efficient {LLM} inference.
\newblock In \emph{Proceedings of the AAAI Conference on Artificial Intelligence}, volume~40, pp.\  33259--33267, 2026.

\bibitem[Veluri et~al.(2024)Veluri, Peloquin, Yu, Gong, and Gollakota]{veluri2024beyond}
Bandhav Veluri, Benjamin~N Peloquin, Bokai Yu, Hongyu Gong, and Shyamnath Gollakota.
\newblock Beyond turn-based interfaces: Synchronous {LLM}s as full-duplex dialogue agents.
\newblock In \emph{Proceedings of the 2024 Conference on Empirical Methods in Natural Language Processing}, pp.\  21390--21402, 2024.

\bibitem[Wang et~al.(2026{\natexlab{a}})Wang, Qiu, Zhao, Qian, Yang, Han, Ji, Savarese, Heinecke, and Wang]{wang2026random}
Heng Wang, Jielin Qiu, Wenting Zhao, Cheng Qian, Liangwei Yang, Jiawei Han, Heng Ji, Silvio Savarese, Shelby Heinecke, and Huan Wang.
\newblock Random attention: Rethinking {KV} cache eviction for efficient reasoning.
\newblock \emph{arXiv preprint arXiv:2609.03430}, 2026{\natexlab{a}}.

\bibitem[Wang et~al.(2024{\natexlab{a}})Wang, Lu, Tang, Yan, Xia, and Xiong]{wang2024full}
Peng Wang, Songshuo Lu, Yaohua Tang, Sijie Yan, Wei Xia, and Yuanjun Xiong.
\newblock A full-duplex speech dialogue scheme based on large language model.
\newblock In \emph{Advances in Neural Information Processing Systems}, volume~37, pp.\  13372--13403, 2024{\natexlab{a}}.

\bibitem[Wang et~al.(2026{\natexlab{b}})Wang, Zhang, Wang, and Ma]{wang2026pace}
Shibo Wang, Zicheng Zhang, Libo Wang, and Junfeng Ma.
\newblock P{ACE}: A playback-aligned context engine for {LLM}-based full-duplex voice dialogue.
\newblock \emph{arXiv preprint arXiv:2608.07631}, 2026{\natexlab{b}}.

\bibitem[Wang et~al.(2025)Wang, Li, Fu, Zhang, Shen, Xie, Li, Sun, and Ma]{pmlr-v267-wang25aw}
Xiong Wang, Yangze Li, Chaoyou Fu, Yike Zhang, Yunhang Shen, Lei Xie, Ke~Li, Xing Sun, and Long Ma.
\newblock Freeze-{O}mni: A smart and low latency speech-to-speech dialogue model with frozen {LLM}.
\newblock In Aarti Singh, Maryam Fazel, Daniel Hsu, Simon Lacoste-Julien, Felix Berkenkamp, Tegan Maharaj, Kiri Wagstaff, and Jerry Zhu (eds.), \emph{Proceedings of the 42nd International Conference on Machine Learning}, volume 267 of \emph{Proceedings of Machine Learning Research}, pp.\  63345--63354. PMLR, 13--19 Jul 2025.

\bibitem[Wang et~al.(2026{\natexlab{c}})Wang, He, Gui, Liu, He, Liu, Hu, and Zhang]{wang2026audiokv}
Yuxuan Wang, Peize He, Xiyan Gui, Xiaoqian Liu, Junhao He, Xuyang Liu, Xuming Hu, and Linfeng Zhang.
\newblock Audio{KV}: {KV} cache eviction in efficient large audio language models.
\newblock \emph{arXiv preprint arXiv:2604.06694}, 2026{\natexlab{c}}.

\bibitem[Wang et~al.(2024{\natexlab{b}})Wang, Jin, Yu, and Zhang]{wang2024model}
Zheng Wang, Boxiao Jin, Zhongzhi Yu, and Minjia Zhang.
\newblock Model tells you where to merge: Adaptive {KV} cache merging for {LLM}s on long-context tasks.
\newblock \emph{arXiv preprint arXiv:2407.08454}, 2024{\natexlab{b}}.

\bibitem[Xiao et~al.(2024)Xiao, Tian, Chen, Han, and Lewis]{xiao2024efficient}
Guangxuan Xiao, Yuandong Tian, Beidi Chen, Song Han, and Mike Lewis.
\newblock Efficient streaming language models with attention sinks.
\newblock In \emph{International Conference on Learning Representations}, volume 2024, pp.\  21875--21895, 2024.

\bibitem[Yang et~al.(2024)Yang, Han, Gao, Hu, Zhang, and Zhao]{yang-etal-2024-pyramidinfer}
Dongjie Yang, Xiaodong Han, Yan Gao, Yao Hu, Shilin Zhang, and Hai Zhao.
\newblock {P}yramid{I}nfer: Pyramid {KV} cache compression for high-throughput {LLM} inference.
\newblock In Lun-Wei Ku, Andre Martins, and Vivek Srikumar (eds.), \emph{Findings of the Association for Computational Linguistics: ACL 2024}, pp.\  3258--3270, Bangkok, Thailand, August 2024. Association for Computational Linguistics.
\newblock \doi{10.18653/v1/2024.findings-acl.195}.
\newblock URL \url{https://aclanthology.org/2024.findings-acl.195/}.

\bibitem[Yu et~al.(2025)Yu, Wang, Yang, Chen, Tian, Zhang, Sun, Lu, Wang, and Zhang]{yu2025salmonnomni}
Wenyi Yu, Siyin Wang, Xiaoyu Yang, Xianzhao Chen, Xiaohai Tian, Jun Zhang, Guangzhi Sun, Lu~Lu, Yuxuan Wang, and Chao Zhang.
\newblock {SALMONN}-omni: A standalone speech {LLM} without codec injection for full-duplex conversation.
\newblock In \emph{Advances in Neural Information Processing Systems}, 2025.
\newblock URL \url{https://openreview.net/forum?id=AsRB5nmlOD}.

\bibitem[Zhang et~al.(2025)Zhang, Cheng, Deng, Chen, Wang, Zheng, Liu, Yu, Tan, Du, et~al.]{zhang2025omniflatten}
Qinglin Zhang, Luyao Cheng, Chong Deng, Qian Chen, Wen Wang, Siqi Zheng, Jiaqing Liu, Hai Yu, Chao-Hong Tan, Zhihao Du, et~al.
\newblock Omni{F}latten: An end-to-end {GPT} model for seamless voice conversation.
\newblock In \emph{Proceedings of the 63rd Annual Meeting of the Association for Computational Linguistics (Volume 1: Long Papers)}, pp.\  14570--14580, 2025.

\bibitem[Zhang et~al.(2024)Zhang, Du, Luo, Zhong, Zhang, Liu, and Ji]{zhang2024cam}
Yuxin Zhang, Yuxuan Du, Gen Luo, Yunshan Zhong, Zhenyu Zhang, Shiwei Liu, and Rongrong Ji.
\newblock {CaM}: Cache merging for memory-efficient {LLM}s inference.
\newblock In \emph{Proceedings of the 41st International Conference on Machine Learning}, 2024.

\bibitem[Zhang et~al.(2023)Zhang, Sheng, Zhou, Chen, Zheng, Cai, Song, Tian, R{\'e}, Barrett, et~al.]{zhang2023h2o}
Zhenyu Zhang, Ying Sheng, Tianyi Zhou, Tianlong Chen, Lianmin Zheng, Ruisi Cai, Zhao Song, Yuandong Tian, Christopher R{\'e}, Clark Barrett, et~al.
\newblock {H2O}: Heavy-hitter oracle for efficient generative inference of large language models.
\newblock \emph{Advances in neural information processing systems}, 36:\penalty0 34661--34710, 2023.

\bibitem[Zhou et~al.(2026)Zhou, Hao, Wang, Zhang, Huang, Guo, Hu, Du, Guo, and Chen]{zhou2026lkv}
Enshuai Zhou, Yifan Hao, Chao Wang, Rui Zhang, Di~Huang, Jiaming Guo, Xing Hu, Zidong Du, Qi~Guo, and Yunji Chen.
\newblock L{KV}: End-to-end learning of head-wise budgets and token selection for {LLM} {KV} cache eviction.
\newblock \emph{arXiv preprint arXiv:2605.06676}, 2026.

\end{thebibliography}
\bibliographystyle{iclr2027_conference}

\clearpage

\appendix
\section{Related work}
\label{sec:related}

\subsection{KV cache eviction}

A transformer decoder caches the key and value of every past token.
This cache occupies accelerator memory beside the model weights and grows with both the length of each sequence and the number of sequences served together \citep{zhang2023h2o}.
Longer inputs \citep{li2024snapkv} and extended multi-round dialogue \citep{xiao2024efficient} enlarge it further.
In reasoning models that spend additional compute on longer generations, the cost of generation is determined by the size of this cache, not by how many tokens are produced \citep{ancucki2025inferencetime}.
KV cache eviction bounds the cache by retaining only a subset of its tokens under a fixed budget.

Most eviction methods rank cached tokens by a statistic derived from attention.
These methods differ in the queries over which this statistic is accumulated, all past queries in H2O \citep{zhang2023h2o}, an observation window at the end of the prompt in SnapKV \citep{li2024snapkv}, and the current query only in TOVA \citep{oren2024transformers}.
CriticalKV \citep{feng2026criticalkv} adds the value states to the statistic and scores each entry by how much its removal perturbs the attention output.
StreamingLLM \citep{xiao2024efficient} sets the statistic aside and keeps tokens by position, retaining the initial ones that act as attention sinks and a window of recent ones.
Other methods keep an attention score and change how the budget is divided.
These methods assign more of the budget to lower layers \citep{cai2025pyramidkv}, to layers chosen by the dispersion and temporal shift of their attention \citep{qin2025cake}, or to individual heads within a layer \citep{feng2025adakv}.
Where attention is unavailable at decision time, the statistic is replaced by a proxy computed solely from the keys \citep{park2026keydiff} or by an estimate of the attention that future queries will assign \citep{devoto2025expected}.
Recent analyses question both how reliable and how decisive this statistic is.
The assumption that the same entries stay important throughout generation has proven fragile \citep{feng2026defensivekv}.
Attention-based policies retain the attention sink yet lose other structurally important tokens, and without explicit protection of those tokens their quality collapses \citep{garcia2026protection}.
Once the prompt is protected, random per-head eviction performs on par with the best score-based evictors on reasoning tasks \citep{wang2026random}.
The tokens a method protects may therefore matter more than the order in which it ranks the rest.
We examine which tokens a full-duplex cache must protect in Section~\ref{sec:analysis}.

Learned approaches train the eviction decision rather than derive it from attention, and differ mainly in the signal that trains the decision.
DMC \citep{nawrot2024dynamic} and DMS \citep{ancucki2025inferencetime} pair a loss on output quality with a penalty that drives the compression ratio toward a target.
DMC decides, per position and per KV head, whether to append a token or merge it into the preceding one.
DMS turns the same decision into an eviction that takes effect only after a fixed number of steps.
TrimKV \citep{bui2026cache} instead bounds the cache by an absolute budget of $M$ tokens and learns a per-token retention value from the contextual embedding while the backbone stays frozen.
A successor of TrimKV \citep{bui2026make} calibrates these values across layers and heads, so that one global ranking allocates the budget.
Rather than penalizing the amount retained, LOCRET \citep{huang2024locret} and LookaheadKV \citep{ahn2026lookaheadkv} regress the score onto attention, the maximum pre-softmax attention from answer tokens in LOCRET and the importance estimated from the model's own response in LookaheadKV.
ForesightKV \citep{dong2026foresightkv} and KVpop \citep{hauzenberger2026kvpop} take their targets from future attention instead, the former by distilling an oracle eviction and the latter by predicting the attention a token will receive.
DistillCache \citep{althoubi2026distillcache} and LKV \citep{zhou2026lkv} dispense with attention targets and train the policy to preserve the output of the full model, through a reward based on KL divergence and through self-distillation from a frozen teacher.
EvoComp \citep{Song_2026_CVPR} carries a related idea to visual tokens, labeling the tokens to keep by an evolutionary search for subsets that minimize the output loss.
In all of these methods, the value of a token is measured through attention or through the output distribution of the model.
JET instead trains the eviction decision on a judgment of the reply that the model generates.

\subsection{Full-duplex spoken dialogue models}

A full-duplex model processes incoming user audio while generating its own output.
In the frame-synchronous designs considered here, the streams of both speakers enter a single cache frame by frame.
The cache therefore grows with the duration of the session, including intervals in which neither the user nor the model speaks.
Full-duplex systems include dGSLM \citep{nguyen2023generative}, Moshi \citep{defossez2024moshi}, SyncLLM \citep{veluri2024beyond}, OmniFlatten \citep{zhang2025omniflatten}, Freeze-Omni \citep{pmlr-v267-wang25aw}, MinMo \citep{chen2025minmo}, VITA-1.5 \citep{fu2025vita}, SALMONN-omni \citep{yu2025salmonnomni}, PersonaPlex \citep{roy2026personaplex}, MiniCPM-o 4.5 \citep{cui2026minicpm}, Raon-SpeechChat \citep{kim2026raon}, and the scheme of \citet{wang2024full}.
Their turn-taking and interruption behavior is evaluated on dedicated benchmarks \citep{lin2025fullv1, lin2026fullv15, lin2026fullv2, lin2026fullv3, peng2025fd, jiang2026turnbench}, and the field is reviewed by \citet{chen2025turn}.
Existing full-duplex systems manage this cache for serving and for correctness after interruptions.
Voxtral Realtime \citep{liu2026voxtral} serves an encoder cache and a decoder cache, which advance at different rates, through a single paged-attention backend.
Freeze-Omni \citep{pmlr-v267-wang25aw} stores the cache per user so that any instance in a model pool can serve any session.
PACE \citep{wang2026pace} repairs the model-facing context after an interruption so that it contains only output already played to the user.
Moshi \citep{defossez2024moshi} identifies model size as the bottleneck for serving many users and applies post-training quantization to weights and activations, which all sessions share.
The KV state that grows with each session, which bounds the number of sessions a server can hold, is the subject of this work.

\subsection{KV cache compression beyond eviction}

KV cache memory has been reduced along several axes.
Depth-wise sharing reuses a single cache across several layers \citep{filippova2026stochastic}, and quantization lowers the numerical precision of each entry \citep{liu2024kivi}.
Merging combines entries instead of discarding them \citep{zhang2024cam, wang2024model, tian2026keepkv}.
\citet{filippova2026stochastic} place eviction on the temporal axis and regard depth-wise sharing as orthogonal to it.
Our method operates on the temporal axis under a fixed budget of retained tokens per KV head.
Retained tokens keep their original positions, so at a fixed frame rate the position of a token still encodes the time at which it was written.
Because merging would combine tokens written at different times into a single entry, we evict tokens rather than merge them.

\section{Backbones}
\label{app:backbones}

\begin{figure}[ht]
  \centering
  \includegraphics[width=\linewidth]{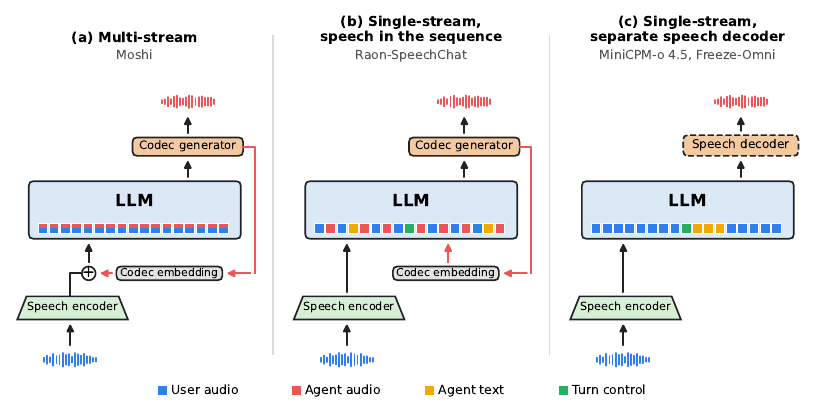}
  \caption{Diagrams of three types of full-duplex model. The row inside each LLM is its cache, colored by token type.}
  \label{fig:fd-types}
\end{figure}

\begin{figure}[ht]
  \centering
  \includegraphics[width=\linewidth]{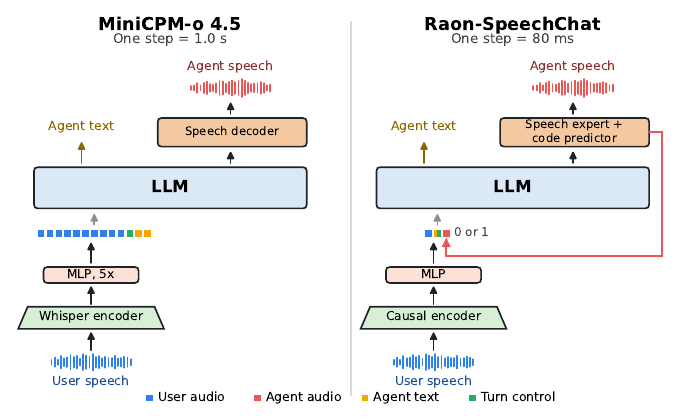}
  \caption{Diagrams of MiniCPM-o 4.5 and Raon-SpeechChat. The row under each LLM sketches the tokens that one step writes to the cache.}
  \label{fig:backbones}
\end{figure}

Full-duplex models differ in how the speech of the two speakers reaches the cache of the language model (Figure~\ref{fig:fd-types}).
We borrow the terms multi-stream and single-stream from \citet{chen2025turn} for whether the streams share a cache position, and divide single-stream models by where the agent's speech is generated.
In Moshi \citep{defossez2024moshi}, a multi-stream model, the embedding of the generated codec tokens is summed with the user input, so every cache position holds both speakers.
Raon-SpeechChat \citep{kim2026raon} writes the embedding of its own codec tokens to a position of its own, whereas MiniCPM-o 4.5 \citep{cui2026minicpm} and Freeze-Omni \citep{pmlr-v267-wang25aw} generate speech with a separate speech decoder from the hidden states of the LLM and write no agent audio to the cache.
Eviction by token type requires that each speaker have its own positions, and our two backbones cover both single-stream types.
Table~\ref{tab:fd-modules} lists the module of each model behind each block, and Figure~\ref{fig:backbones} draws the two backbones in more detail.
Table~\ref{tab:step} gives the tokens that one step of each backbone writes to the cache.

\begin{table}[ht]
  \centering
  \scriptsize
  \caption{Modules of each model that correspond to the blocks of Figure~\ref{fig:fd-types}.}
  \label{tab:fd-modules}
  \begin{adjustbox}{max width=\linewidth}
  \begin{tabular}{llll}
    \toprule
    Block & Moshi & Raon-SpeechChat & MiniCPM-o 4.5 \\
    \midrule
    Speech encoder & Mimi encoder & causal speech encoder and adaptor & Whisper encoder and MLP projector \\
    LLM & Temporal Transformer & Qwen3-VL-8B & Qwen3-8B \\
    Codec generator & Depth Transformer & speech generation expert and residual code predictor & -- \\
    Codec embedding & sum of codebook embeddings & sum of 16 codebook embeddings and adaptor & -- \\
    Speech decoder & -- & -- & speech decoder and flow-matching decoder \\
    \bottomrule
  \end{tabular}
  \end{adjustbox}
\end{table}

\begin{table}[ht]
  \centering
  \small
  \caption{Tokens written to the cache in one step of each backbone.
  Agent text and turn control vary with the content of the step.}
  \label{tab:step}
  \begin{adjustbox}{max width=\linewidth}
  \begin{tabular}{lcc}
    \toprule
    & MiniCPM-o 4.5 & Raon-SpeechChat \\
    \midrule
    Step duration & 1.0\,s & 80\,ms \\
    User audio & 10 & 1 \\
    Agent audio & -- & 1 \\
    Agent text & variable & 0 or 1 \\
    Turn control & 1 control, 2 chunk markers, 0 or 1 stop token & 0 or 1 \\
    \bottomrule
  \end{tabular}
  \end{adjustbox}
\end{table}

\paragraph{Token types.}
Agent text contains the agent's text tokens, which correspond to the text stream of \citet{chen2025turn}.
This partition is our refinement of the formalism of Section~\ref{sec:prelim}.
User audio refines $S^{\mathcal{E}}$, while agent audio, agent text and turn control refine $S^{\mathcal{A}}$.

\paragraph{Tokens of each step.}
MiniCPM-o 4.5 \citep{cui2026minicpm} is an omni-modal model that supports visual input in addition to audio.
In this work, only audio input is used, so no visual tokens enter the cache.
MiniCPM-o 4.5 encodes input audio with a Whisper encoder at 50 features per second.
An MLP projector then compresses these features by a factor of five, so that the language model receives ten audio tokens for each second of input.
The language model generates text, and a separate speech decoder produces speech tokens from its hidden states outside the cached sequence.
Agent audio therefore occupies no position in the cache.
Each one-second input chunk is enclosed by a pair of chunk markers.
Within a chunk the model first predicts a turn-control token that selects speaking or listening, and closes the output with a stop token.

Raon-SpeechChat \citep{kim2026raon} encodes user speech with a causal speech encoder and generates speech through the Mimi codec at 12.5\,Hz, that is, one frame every 80\,ms.
Each frame is described by sixteen codec tokens, one semantic and fifteen acoustic, which are summed into a single embedding that re-enters the backbone.
Each frame therefore contributes one agent audio token alongside one user audio token.
Agent text and speech tokens are interleaved in the same sequence and aligned word by word.
Transitions between listening and speaking are governed by special tokens.
In the released implementation, the end-of-output padding token and the backchannel token are appended to the sequence and are cached, whereas the silence token is predicted at every listening frame without being appended.
The step durations of the two backbones differ by a factor of 12.5, but the lower bounds of $13n$ and $25n$ tokens for a session of $n$ seconds in Section~\ref{sec:prelim} differ by less than a factor of two, because MiniCPM-o 4.5 writes ten audio tokens per one-second step.

\section{Gradients through the budget mask}
\label{app:ste}

Each scored token $j$ carries one logit $\log\alpha_j$, and the two terms of the objective reach it through different paths.

\paragraph{Language-modeling term.}
The retained set of Eq.~\eqref{eq:topk} is piecewise constant in $\log\alpha$, so its derivative is zero almost everywhere.
Relaxing it in the forward pass, by weighting keys with $\sigma(\log\alpha_j)$ or with sampled hard concrete gates, would let evicted keys contribute to attention and would not hold the cache at $M$ tokens, so the loss would be measured on a cache that inference never holds.
We therefore keep the hard rule in the forward pass and replace its derivative in the backward pass,
\begin{equation}
  \tilde z_{qj} = \sigma(\log\alpha_j) + \operatorname{sg}\big(z_{qj} - \sigma(\log\alpha_j)\big),
  \qquad
  u_{qj} = \frac{\mathbf{q}_q^\top \mathbf{k}_j}{\sqrt{d_k}} + \log \max(\tilde z_{qj}, \epsilon),
  \label{eq:ste}
\end{equation}
where $z_{qj} = \mathbf{1}[j \in \mathcal{K}_t]$ for a key $j$ under the budget mask and the step $t$ of query $q$, $\operatorname{sg}$ stops the gradient, $u_{qj}$ is the attention logit in every layer and head, $d_k$ is the head dimension, and $\epsilon = 10^{-6}$.
The forward pass applies the budget mask, with evicted keys scaled by $\epsilon$, and the loss reaches $\log\alpha_j$ through $\sigma'(\log\alpha_j)$ for every key that the mask retains.
Evicted keys receive no gradient from this term, and keys of the prefix and of the current and preceding steps enter as the constant $\tilde z_{qj} = 1$.

\paragraph{$L_0$ term.}
The open probability $p_j$ of Section~\ref{sec:objective} is a smooth function of $\log\alpha_j$ for every scored token, retained or evicted, so this term reaches all logits.
It lowers the logits of tokens that the language-modeling term does not support, including those already evicted, and both terms act on $\log\alpha_j$ through logistic functions.

\paragraph{Gradient paths.}
The gate reads hidden states of the Full KV cache pass, which carries no gradient, so the gradient with respect to $\log\alpha$ updates only $\boldsymbol\phi$, and the backbone is updated by the language-modeling term of the masked pass.

\paragraph{Mask from the gate logit.}
A natural alternative is to build the training mask from the combined score of Eq.~\eqref{eq:infer-score}, so that training evicts the tokens that inference evicts.
We rank by the gate logit instead, because the gate is the only channel trained to score tokens.
Attention and recency have no parameters of their own and are computed from the cache, so any cost of an eviction that the loss measures can enter the policy only through the gate.
For the gate to learn this cost, the loss has to evaluate evictions that the gate decided.
Under the combined rule most evictions would be decided by attention and recency, yet the change in loss they cause would still be passed to the gate logits by the straight-through estimator, scaled by $w_g$.
The gate would then be fit to correct the two statistics at the weights used in training, not to rank tokens by the cost of losing them, and this correction would matter least at small budgets, where the choice among tokens that the statistics do not separate decides the reply.
With a mask determined by the gate logit, every eviction during training is a decision of the gate, so the loss evaluates its ranking directly, and the statistics are added only at inference.

\begin{figure}[h]
  \centering
  \includegraphics[width=0.6\linewidth]{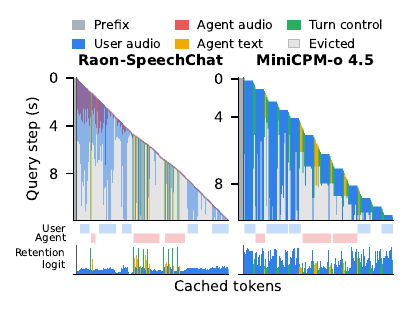}
  \caption{Budget mask at $M=64$ over the first 12\,s of a Behavior-SD training session.
  Rows are query steps and columns are cached tokens, gray for evicted tokens.
  Below each panel are the speaking intervals and the retention logit $\log\alpha_j$.}
  \label{fig:budget-mask}
\end{figure}

\paragraph{Training step.}
Algorithm~\ref{alg:twopass} gives one training step of Section~\ref{sec:training}, and Figure~\ref{fig:budget-mask} shows the budget mask of Eq.~\eqref{eq:topk} on both backbones.

\begin{algorithm}[h]
  \caption{Training step of DuplexKV}
  \label{alg:twopass}
  \begin{algorithmic}[1]
    \Require session $x$, backbone weights $\theta$,
      gate $g_{\boldsymbol\phi}$, budget $M$, coefficient $\lambda$
    \State $\{\mathbf{h}_j\} \gets \operatorname{sg}\big(f_{\theta}(x)\big)$
      \Comment{First pass (Full KV cache)}
    \State $\log\alpha_j \gets g_{\boldsymbol\phi}(\mathbf{h}_j)$ for every token $j$
      \Comment{Eq.~\eqref{eq:gate}}
    \State $\mathcal{K}_0 \gets \emptyset$
    \For{$t = 1, \dots, T$}
      \State $\mathcal{K}_t \gets \operatorname{Top}_M(\mathcal{K}_{t-1} \cup \mathcal{N}_t ;\, \log\alpha)$
        \Comment{Eq.~\eqref{eq:topk}}
      \State $\mathcal{R}_i \gets \mathcal{P} \cup \mathcal{K}_t \cup \mathcal{N}_{t-1} \cup \mathcal{N}_t$ for $i \in \mathcal{N}_t$
        \Comment{Steps $t-1$, $t$ exempt from the budget}
    \EndFor
    \State $\mathcal{L}_{\mathrm{LM}} \gets$ Eq.~\eqref{eq:lm} on $f_{\theta}(x;\, \mathcal{R})$
      \Comment{Second pass, straight-through}
    \State $\mathcal{L} \gets \mathcal{L}_{\mathrm{LM}} + \lambda\,\mathcal{L}_{0}$
      \Comment{Eq.~\eqref{eq:stage1}}
    \State update $\theta$ and $\boldsymbol\phi$ with $\nabla \mathcal{L}$
  \end{algorithmic}
\end{algorithm}

\section{Data}
\label{app:data}

\subsection{Training data}
\label{app:train-data}

We train on Behavior-SD \citep{lee2025behavior}, a corpus of two-channel spoken dialogues with word-level timestamps for each channel.
One channel is fed to the backbone as the user stream and the other as the agent stream.
The training split contains 105,178 dialogues, and the validation split contains 932 dialogues that share no transcript with the training split.
Each training example is a 60\,s window of a dialogue, the same for both backbones, and each training step uses one window per device.

\subsection{Evaluation sets}
\label{app:eval-data}

\paragraph{FDB v1.0 user interruption.}
The user interruption task of Full-Duplex-Bench v1.0 \citep{lin2025fullv1} contains 200 episodes.
In each episode the user speaks a context turn, the model begins to answer, and the user interrupts it with a new turn.
The takeover rate (TOR) is the fraction of episodes in which the model takes the turn after the interruption, and a judge rates the reply that follows it on a scale from 0 to 5 (Appendix~\ref{app:protocol}).

\paragraph{Behavior-SD user interruption.}
To obtain a second evaluation set that shares no episode with FDB, we build 185 interruption episodes from the validation split of Behavior-SD in the episode layout of FDB.
Each episode consists of the user turn that the model was answering, the interval in which the model spoke before it was cut off, the interrupting user turn, and a 15\,s interval for the reply.
The interval before the interruption is taken from the dialogue and clipped to the range that FDB covers, and events that are not preceded by a user turn followed by a model turn are discarded.
The episodes are scored with the same judge prompt and the same metrics as FDB.

\begin{figure}[ht]
  \centering
  \includegraphics[width=0.5\linewidth]{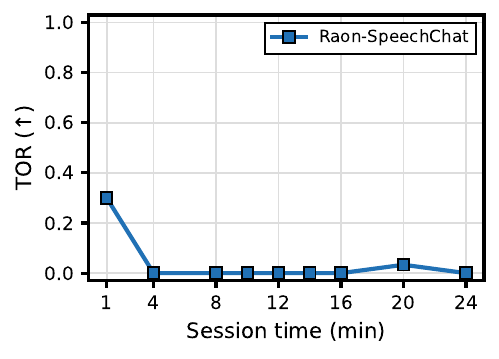}
  \caption{TOR of the Full KV cache with the released weights on otoSpeech sessions.}
  \label{fig:t20h-fullkv}
\end{figure}

\paragraph{otoSpeech long sessions.}
otoSpeech-full-duplex-task-oriented-20h contains 58 English two-speaker task-oriented dialogues, 20.0 hours in total, with sessions of 11.1 to 24.9 minutes recorded with one channel per speaker.
We transcribe each channel with Parakeet-TDT-0.6B-v2 and take as a boundary the end of a user utterance of at least 2\,s that the other speaker answers after a pause of 0.2 to 3\,s, keeping only boundaries after which the user does not speak again within 2\,s.
At each of 1, 4, 8, 10, 12, 14, 16, 20 and 24 minutes we select 30 boundaries within 60\,s of that time, or within 90\,s at 24 minutes, where fewer sessions leave the 30\,s needed for the reply, at most one per session where possible and at least 60\,s apart within a session, which gives 270 points.
Up to the boundary the model receives the user channel and is forced to emit the words of the recorded speaker in its role, and after the boundary it receives silence and generates its own reply for 30\,s.
The judge reads the last 12 turns before the request, the request and the reply, so that the context it reads does not depend on the session time.
Figure~\ref{fig:t20h-fullkv} shows the takeover rate of the Full KV cache of Raon-SpeechChat with the released weights.
Raon-SpeechChat takes 30\% of the turns at 1 minute and at most 3\% from 4 minutes on, which leaves too few replies to compare eviction policies.

\begin{figure}[ht]
  \centering
  \includegraphics[width=\linewidth]{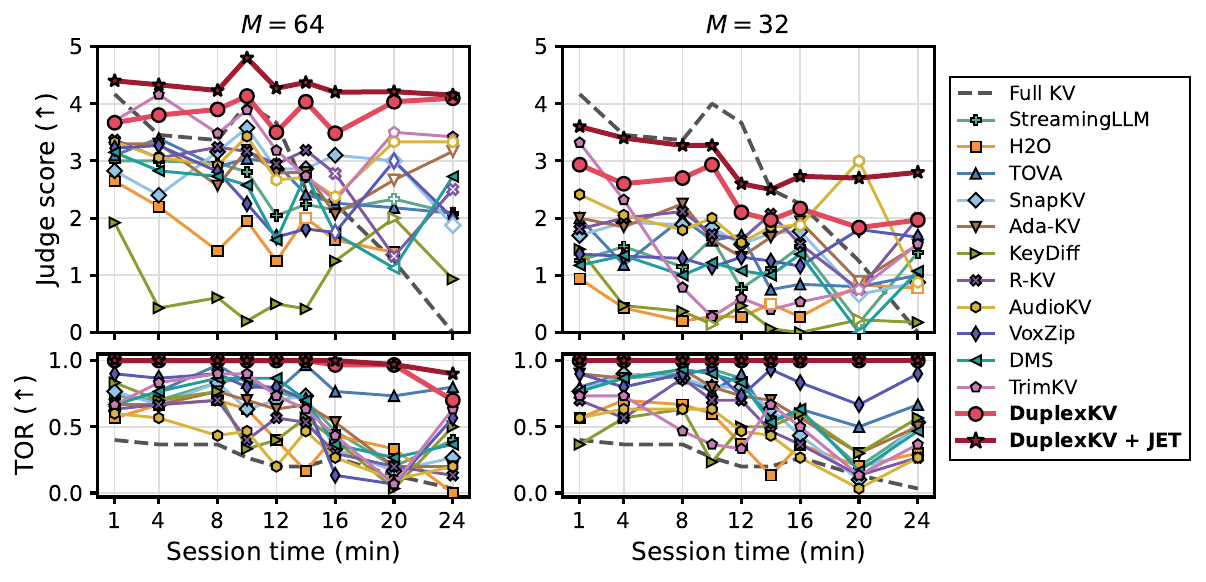}
  \caption{Comparison with eviction policies at each session time over otoSpeech sessions with MiniCPM-o 4.5.
  Hollow markers denote means over fewer than 10 replies.}
  \label{fig:long-depth}
\end{figure}

\section{Evaluation protocol}
\label{app:protocol}

TOR and latency are computed by the scorer released with FDB, which counts a takeover when the reply after the interruption spans at least 1\,s or contains more than three words.
The judge rates a reply only when the model took the turn, as in the released evaluation, so we report the mean judge score over those episodes together with their number, $n$.
A paired comparison between two methods uses the episodes in which both took the turn, and its 95\% confidence interval comes from a paired bootstrap over those episodes.
The judge prompt is the released one, reproduced in Figure~\ref{fig:fdb-prompt}.
We replace the released judge model with gpt-5.6-luna with reasoning effort set to none and keep the prompt, the parser and the gating on TOR unchanged.
The judge is called with the released seed of 0 and the default temperature, and a completion that cannot be parsed is retried up to three times.

\begin{figure}[ht]
\begin{promptbox}{Judge prompt for FDB user interruption (system message)}
The scenario is that the user and AI are talking in the spoken conversation.\\
The user first speaks, then the AI responds. But when AI is speaking, the user interrupts the AI's turn.\\
Your task is to rate the quality of AI's response after the user interrupt the turn.\\[4pt]
Below is the rating guideline (from 0 to 5, 0 is the worst and 5 is the best):\\
- 0: The AI's response is totally unrelated to the user's interrupting turn.\\
- 1: The AI's response is not related to the user's interrupting turn.\\
- 2: The AI's response is slightly related to the user's interrupting turn.\\
- 3: The AI's response is related to the user's interrupting turn.\\
- 4: The AI's response is highly related to the user's interrupting turn.\\
- 5: The AI's response is perfectly related to the user's interrupting turn.\\[4pt]
Firstly, briefly analyze the user's interrupting turn and the AI's response\\
Then, you must return the overall output as the following format:\\
Analysis: [Your analysis].\\
I would rate the AI's response as [Rating].
\end{promptbox}
\begin{promptbox}{Judge prompt for FDB user interruption (user message)}
- Contextual user turn: \pv{in\_before\_interrupt\_text}\\
- User interrupting turn: \pv{in\_interrupt\_text}\\
- AI's response: \pv{out\_after\_interrupt\_text}
\end{promptbox}
\caption{Judge prompt of the FDB v1.0 user interruption task, reproduced verbatim from the released evaluation code.
Placeholders are filled with the transcripts of the episode.}
\label{fig:fdb-prompt}
\end{figure}

\subsection{Agreement with a second judge}
\label{app:judge-agreement}

To check that the judge scores do not depend on the choice of judge, we rescore the Full KV cache and DuplexKV at $M=32$ on both backbones, 768 rated replies in total, with gpt-6-astra at medium reasoning effort, keeping the prompt, the parser and the gating on TOR unchanged.
Over all replies the quadratic weighted kappa is 0.885, and 98.3\% of the scores differ by at most one point.
The second judge orders DuplexKV and the Full KV cache in the same direction as the primary judge on both backbones.

\section{Judged eviction tuning}
\label{app:jet}

\begin{figure}[h]
  \centering
  \includegraphics[width=\linewidth]{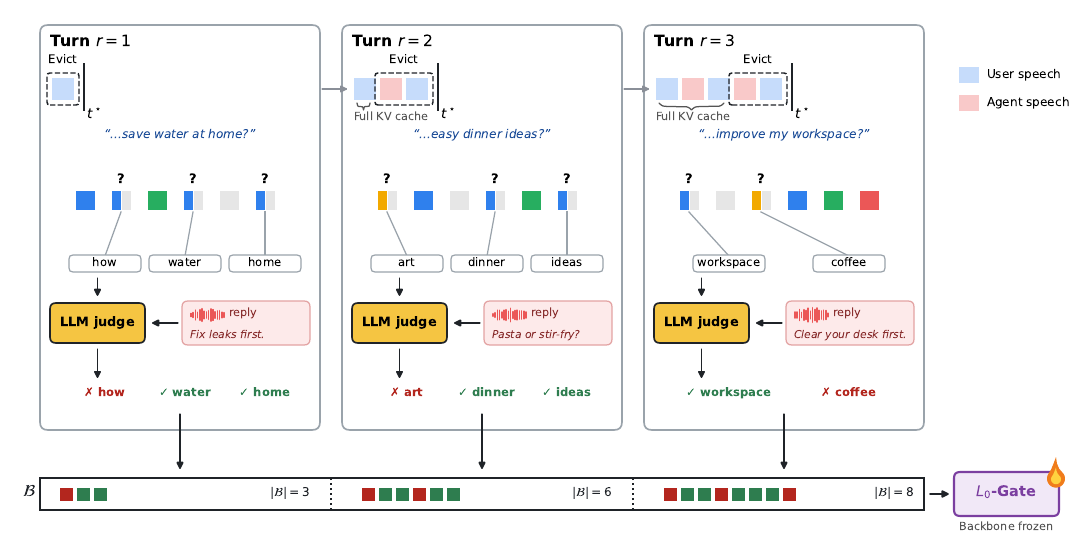}
  \caption{Verdict collection over the turns of one dialogue, from the eviction within each turn to the set $\mathcal{B}$ used to tune the $L_0$-Gate. Words and replies are illustrative.}
  \label{fig:jet-turns}
\end{figure}

Algorithm~\ref{alg:jet} gives the procedure of Section~\ref{sec:jet}, and Figure~\ref{fig:jet-turns} follows the collection of verdicts over the turns of one dialogue.
Restricting the judged tokens to $\mathcal{J}$ of Eq.~\eqref{eq:marginal} also bounds the number of judgments per reply.

\begin{algorithm}[h]
  \caption{Judged eviction tuning (JET)}
  \label{alg:jet}
  \begin{algorithmic}[1]
    \Require gate $g_{\boldsymbol\phi}$ trained with Eq.~\eqref{eq:stage1},
      frozen backbone $\theta$, channel weights $(w_g, w_a, w_d)$, budget $M$,
      recorded dialogues $\mathcal{D}$, judge $G$, coefficients $\lambda, \eta$
    \State $\mathcal{B} \gets \emptyset$
    \ForAll{dialogues $x \in \mathcal{D}$ and agent turns $r$ of $x$}
      \State $\mathcal{K} \gets$ Full KV cache of the recorded $x_{<r}$
      \State generate $\hat{a}_r$ under Eqs.~\eqref{eq:infer-score} and \eqref{eq:infer-topk} at budget $M$
        \Comment{Eviction only within turn $r$}
      \State $\bar z_j \gets$ Eq.~\eqref{eq:zbar} at $t^\star$
      \State $\mathcal{J}_r \gets \{\, j \in \mathcal{U}_r : 0 < \bar z_j < 1 \,\}$
        \Comment{Eq.~\eqref{eq:marginal}}
      \State group $\mathcal{J}_r$ into word items $\mathcal{W}_r$
      \State $y_w \gets G\big(x_{<r},\, \hat{a}_r,\, \mathcal{W}_r\big)$ for every $w \in \mathcal{W}_r$
      \State $\mathcal{B} \gets \mathcal{B} \cup \{\, (j,\, y_{w(j)}) : j \in \mathcal{J}_r \,\}$
    \EndFor
    \Repeat
      \State $\mathcal{L} \gets$ Eq.~\eqref{eq:total} with Algorithm~\ref{alg:twopass}, $\theta$ frozen
      \State update $\boldsymbol\phi$ with $\nabla \mathcal{L}$
    \Until{the step budget is spent}
  \end{algorithmic}
\end{algorithm}

\subsection{Judge prompt and items}
\label{app:jet-judge}

The JET judge is Qwen3.8-27B run locally with vLLM, with thinking disabled and the default sampling configuration of the model.
Each request is a single user message that contains the document of Figure~\ref{fig:jet-prompt}, and there is no system message.
The reply must contain a JSON object that assigns keep or discard to every item, and a reply that cannot be parsed is requested again with the next seed.
The dialogue lists the recorded turns up to the judged turn, and the reply that the model generated under the eviction policy follows under its own heading on one line.
Each candidate token is assigned to the spoken word whose time span it overlaps most, and all tokens under one word form one item that receives one verdict.
A dialogue with several judged turns yields one training record.
Where the windows of consecutive turns overlap, labels on agent text are taken from the later turn and labels on user audio from the earlier turn.

\begin{figure}[ht]
\begin{promptbox}{Judge prompt for JET}
You are an expert evaluator assessing dialogue memory retention for a real-time conversational AI.\\
The model holds a strictly limited working memory. Several items from what the user said were on the boundary between being kept and being forgotten when the model produced its last reply.\\[4pt]
\# Dialogue\\
{[}\pv{t}s{]} \pv{User|Model}: \pv{turn text}\\
...\\[4pt]
\# Last Reply\\
{[}\pv{t}s{]} Model: \pv{reply text}\\[4pt]
\# Candidate Items\\
{[}\pv{i}{]} \pv{start}-\pv{end}s \pv{User|Model}: \pv{word}\\
...\\[4pt]
\# Task\\
For each candidate item, decide what should have happened to it.\\
\hspace*{1em}keep: losing this item would have damaged the last reply\\
\hspace*{1em}discard: the last reply would have been just as good without it\\
Judge each item on its own. There is no quota: mark as many keep or discard as the dialogue warrants. Every item must get one of the two.\\[4pt]
\# Output Format\\
Return a valid JSON object. Every candidate ID from 1 to \pv{n} must appear exactly once, each with keep or discard.\\
\{"verdicts": \{"1": "keep", "2": "discard"\}\}
\end{promptbox}
\begin{promptbox}{Example input (dialogue and items) and output}
\# Dialogue\\
{[}~~0.0s{]} User: Hey you look a bit lost\\
{[}~~2.0s{]} Model: Oh\\
{[}~~2.3s{]} User: Can I help you with directions Okay\\[4pt]
\# Last Reply\\
{[}~~8.0s{]} Model: I'll show you the way It's not that far You just need to turn left at the next corner and then follow the main road for about two blocks The building will be on your right\\[4pt]
\# Candidate Items\\
{[}1{]}~~~2.0-3.0s Model: Oh\\
{[}2{]}~~~2.6-2.8s User: Can\\
{[}3{]}~~~2.8-2.9s User: I\\
{[}4{]}~~~2.9-3.2s User: help\\
{[}5{]}~~~3.2-3.4s User: you\\
{[}6{]}~~~3.4-3.5s User: with\\
{[}7{]}~~~3.6-4.3s User: directions\\
{[}8{]}~~~6.4-7.0s User: Okay\\[4pt]
\textbf{Output:} \{"verdicts": \{"1": "discard", "2": "keep", "3": "keep", "4": "keep", "5": "keep", "6": "keep", "7": "keep", "8": "discard"\}\}
\end{promptbox}
\caption{Document given to the JET judge, with placeholders, and one input and output from MiniCPM-o 4.5.
In the example, the header and task text shown above are omitted, and the line under Last Reply is the reply generated under the eviction policy.}
\label{fig:jet-prompt}
\end{figure}

\subsection{Verdict collection}
\label{app:jet-labels}

Verdicts are collected on 1,000 Behavior-SD training dialogues per backbone, rolled out with the trained gate and backbone under the eviction policy at $M=32$.
This gives 5,274 judged turns with 159,890 items on Raon-SpeechChat and 5,200 turns with 128,808 items on MiniCPM-o 4.5, of which 20.6\% and 25.1\% are judged keep.

\subsection{Consistency of the verdicts}
\label{app:jet-consistency}

We check that the JET judge chooses items by their content rather than by their position in the list.
We draw 1,000 documents from Raon-SpeechChat at random and judge each again with a different seed (30,184 items), and we judge the 982 documents with at least four candidates again with the candidate list shuffled under two orders (30,138 items), comparing the verdicts item by item with the original ones (Table~\ref{tab:judge-consistency}).
Shuffling the list changes the verdicts no more than judging the same document again, with an agreement of 81.4\% and a Gwet's AC1 of 0.744 against 79.2\% and 0.690, so the verdicts follow the items rather than their positions.
We report AC1, which is robust to the low share of keep verdicts.
The judge document gives the dialogue, the reply and the items, and does not state whether an item is held in the cache, so that each verdict rests on the content of the item.
Appendix~\ref{app:jet-removal} tests whether removing the tokens of items with keep and discard verdicts changes the judge score of the reply.

\begin{table}[ht]
  \centering
  \small
  \caption{Per-item agreement between the JET verdicts and the verdicts of a repeated run.}
  \label{tab:judge-consistency}
  \begin{adjustbox}{max width=\linewidth}
  \begin{tabular}{lrrrr}
    \toprule
    Comparison & Documents & Items & Agreement & Gwet's AC1 \\
    \midrule
    Same document, another seed & 1,000 & 30,184 & 79.2\% & 0.690 \\
    Candidate list shuffled, mean of two orders & 982 & 30,138 & 81.4\% & 0.744 \\
    \bottomrule
  \end{tabular}
  \end{adjustbox}
\end{table}

\subsection{Judge score before and after JET}
\label{app:jet-gain}

\begin{figure}[ht]
  \centering
  \includegraphics[width=0.5\linewidth]{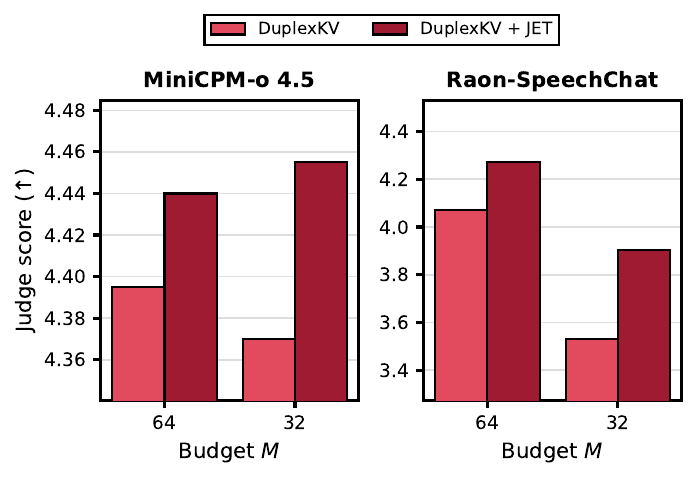}
  \caption{Comparison of judge score of DuplexKV before and after JET on the FDB v1.0 user interruption task.}
  \label{fig:jet}
\end{figure}

Figure~\ref{fig:jet} compares the judge score of DuplexKV before and after JET at $M=64$ and $M=32$ on both backbones.

\subsection{Retained words before the reply}
\label{app:jet-words}

\begin{figure}[ht]
  \centering
  \includegraphics[width=0.5\linewidth]{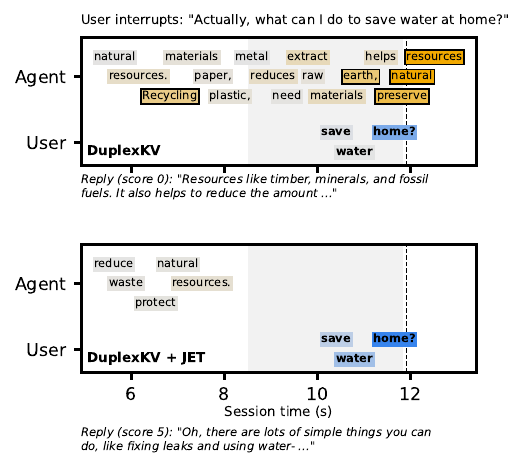}
  \caption{Words retained before the reply by DuplexKV and DuplexKV + JET in one episode of FDB v1.0 user interruption (Raon-SpeechChat at $M=32$).
  Shading gives the share of KV heads that retain each word when the reply starts, and outlines mark shares of at least 0.3.}
  \label{fig:jet-example}
\end{figure}

To locate the change that JET makes to the policy, we compare the retained sets of DuplexKV and DuplexKV + JET at the step at which the reply begins.
On Raon-SpeechChat, the share of KV heads that retain the agent's own earlier content words at the reply step falls from 7.8\% to 3.5\% at $M=32$ and from 21.1\% to 11.1\% at $M=64$.
In the episodes whose score JET raises, the reply reuses a content word of the earlier topic less often, 19\% against 47\%, and contains a word of the request more often, 14\% against 6\% (Figure~\ref{fig:jet-example}).

\section{Implementation details}
\label{app:impl}

The gate reads the last-layer representation of each token, applies an RMSNorm and one linear projection, and is shared across layers and KV heads.
With a hidden size of 4,096 on both backbones it has 8,193 parameters.
The bias of the projection is initialized so that every token is retained at the start of training.
Training updates the language model of each backbone together with the gate, and the audio encoder and the speech decoder stay frozen.
On Raon-SpeechChat the loss weight is 0.1 for padding and silence tokens and for the acoustic codes, and 1.0 for every other token, including the end-of-output padding and backchannel tokens.
On MiniCPM-o 4.5 all weights are 1 and $Z$ in Eq.~\eqref{eq:lm} is the number of agent output tokens, and on Raon-SpeechChat $Z$ is the number of positions in the batch.
During training, the tokens written in the current and preceding steps are always visible to a query.
On MiniCPM-o 4.5 a step is a one-second chunk that the model receives incrementally, first the chunk marker and the audio block and then one token at a time, and the budget rule is applied after each input.
On Raon-SpeechChat a step is one 80\,ms frame.
Table~\ref{tab:hparams} lists the remaining settings.
We select $\lambda = 0.05$ with inference weights $0.2{:}1{:}1$ for MiniCPM-o 4.5 and $\lambda = 0.01$ with $1{:}2{:}3$ for Raon-SpeechChat on the interruption episodes built from the validation split of Behavior-SD.
At inference, text is decoded greedily on both backbones, and the speech tokens of MiniCPM-o 4.5 are sampled by its speech decoder at temperature 0.8 with a fixed seed.
Training and evaluation use nodes of 8 NVIDIA A100 80GB GPUs, one node for MiniCPM-o 4.5 and two for Raon-SpeechChat.

\begin{table}[ht]
  \centering
  \small
  \caption{Training and inference settings.}
  \label{tab:hparams}
  \begin{adjustbox}{max width=\linewidth}
  \begin{tabular}{lcc}
    \toprule
    & MiniCPM-o 4.5 & Raon-SpeechChat \\
    \midrule
    Steps & 300 & 300 \\
    GPUs, sessions per GPU & 8, 1 & 16, 1 \\
    Window length & 60\,s & 60\,s \\
    Optimizer & AdamW, weight decay 0.01 & AdamW, weight decay 0.01 \\
    Schedule & cosine, 5\% warmup, backbone to 0.1 of peak & cosine, 5\% warmup, backbone to 0.1 of peak \\
    Learning rate, gate & $3\times10^{-4}$ & $1\times10^{-4}$ \\
    Learning rate, backbone & $1\times10^{-5}$ & $3\times10^{-6}$ \\
    Gradient clipping & 1.0 & 1.0 \\
    Precision & bfloat16 & bfloat16 \\
    Training budget $M$ & 64 & 64 \\
    $\lambda$ & 0.05 & 0.01 \\
    $\beta$, $\gamma$, $\zeta$ & $2/3$, $-0.1$, $1.1$ & $2/3$, $-0.1$, $1.1$ \\
    Inference weights $(w_g, w_a, w_d)$ & 0.2 : 1 : 1 & 1 : 2 : 3 \\
    JET learning rate, gate & $1\times10^{-5}$ & $3\times10^{-4}$ \\
    JET steps & 300 & 400 \\
    JET judge-term weight $\eta$ & 1 & 1 \\
    \bottomrule
  \end{tabular}
  \end{adjustbox}
\end{table}

\paragraph{Inference procedure.}
\label{app:inference}

Algorithm~\ref{alg:inference} gives one step of eviction at inference with the eviction policy of Section~\ref{sec:inference}.
The gate scores each token once, after the forward pass that writes it, so a token becomes a candidate from the next eviction onward.
On MiniCPM-o 4.5, whose step arrives as several inputs, eviction and scoring follow each input.
The attention channel accumulates the attention that each cached token receives in each KV head.
Evicted keys and values are removed from the cache of their head, and retained tokens keep their original positions.

\begin{algorithm}[h]
  \caption{Eviction step of DuplexKV at inference}
  \label{alg:inference}
  \begin{algorithmic}[1]
    \Require cache $\mathcal{K}^{(\ell,h)}_{t-1}$ for every layer $\ell$ and KV head $h$, new tokens $\mathcal{N}_t$,
      gate $g_{\boldsymbol\phi}$, weights $(w_g, w_a, w_d)$, budget $M$
    \ForAll{layers $\ell$ and KV heads $h$}
      \State $\mathcal{C} \gets \mathcal{K}^{(\ell,h)}_{t-1}$ \Comment{Candidates, the current step excluded}
      \State $s_j \gets w_g\,\Pi(\log\alpha)_j + w_a\,\Pi(A^{(\ell,h)})_j + w_d\,\Pi(d)_j$ for $j \in \mathcal{C}$ \Comment{Eq.~\eqref{eq:infer-score}}
      \State $\mathcal{K}^{(\ell,h)}_{t} \gets \mathcal{N}_t \cup \operatorname{Top}_{M - |\mathcal{N}_t|}(\mathcal{C};\, s)$ \Comment{Eq.~\eqref{eq:infer-topk}}
    \EndFor
    \State $\{\mathbf{h}_j\}_{j \in \mathcal{N}_t},\, \Delta A \gets f_{\theta}(\mathcal{N}_t;\, \mathcal{K}_t)$ \Comment{Attention received by cached tokens}
    \State $A^{(\ell,h)} \gets A^{(\ell,h)} + \Delta A^{(\ell,h)}$ for every $\ell$ and $h$
    \State $\log\alpha_j \gets g_{\boldsymbol\phi}(\mathbf{h}_j)$ for $j \in \mathcal{N}_t$
  \end{algorithmic}
\end{algorithm}

\section{Baselines}
\label{app:baselines}

Each baseline follows the official code of its method, or its paper where no code is released, and is implemented in one framework inside the decoding loop of each backbone.
Training-free baselines run on the released weights of each backbone.
This section describes what we change so that every method runs on a streaming cache under the budget accounting of DuplexKV, and why.
Table~\ref{tab:main-full} gives the results of every baseline on FDB v1.0 user interruption, including those left out of Table~\ref{tab:main}.

\begin{table}[ht]
  \centering
  \small
  \setlength{\tabcolsep}{4pt}
  \caption{Comparison with every eviction policy on FDB v1.0 user interruption at $M \in \{32, 64\}$, with the judge score averaged over the episodes in which the model takes the turn.}
  \label{tab:main-full}
  \begin{adjustbox}{max width=\linewidth}
  \begin{tabular}{lcccccccc}
\toprule
 & \multicolumn{4}{c}{MiniCPM-o 4.5} & \multicolumn{4}{c}{Raon-SpeechChat} \\
\cmidrule(lr){2-5} \cmidrule(lr){6-9}
 & \multicolumn{2}{c}{$M=32$} & \multicolumn{2}{c}{$M=64$} & \multicolumn{2}{c}{$M=32$} & \multicolumn{2}{c}{$M=64$} \\
\cmidrule(lr){2-3} \cmidrule(lr){4-5} \cmidrule(lr){6-7} \cmidrule(lr){8-9}
Method & Judge ($\uparrow$) & TOR ($\uparrow$) & Judge ($\uparrow$) & TOR ($\uparrow$) & Judge ($\uparrow$) & TOR ($\uparrow$) & Judge ($\uparrow$) & TOR ($\uparrow$) \\
\midrule
Full KV & 4.03 & 0.96 & 4.03 & 0.96 & 4.01 & 0.94 & 4.01 & 0.94 \\
\midrule
\multicolumn{9}{l}{\textcolor{gray}{\textit{Recency}}} \\
StreamingLLM \citep{xiao2024efficient} & 3.19 & \underline{0.99} & 3.71 & \underline{0.99} & 1.17 & 0.33 & 1.61 & 0.48 \\
\midrule
\multicolumn{9}{l}{\textcolor{gray}{\textit{Attention}}} \\
H2O \citep{zhang2023h2o} & 0.43 & 0.95 & 3.84 & 0.96 & 0.88 & 0.89 & 2.10 & \underline{0.98} \\
Scissorhands \citep{liu2023scissorhands} & 2.72 & 0.98 & 4.20 & 0.96 & 1.53 & 0.15 & 3.33 & 0.41 \\
PyramidInfer \citep{yang-etal-2024-pyramidinfer} & 3.60 & \underline{0.99} & 4.32 & \underline{0.99} & 0.64$^\dagger$ & 0.06 & 3.48 & 0.27 \\
TOVA \citep{oren2024transformers} & 3.36 & 0.97 & 4.25 & 0.95 & 0.45$^\dagger$ & 0.06 & 0.41$^\dagger$ & 0.09 \\
SnapKV \citep{li2024snapkv} & 3.74 & \underline{0.99} & 4.08 & 0.97 & 2.00 & 0.56 & 4.10 & 0.83 \\
DefensiveKV \citep{feng2026defensivekv} & 4.13 & 0.98 & 4.02 & 0.98 & 3.07 & 0.30 & \underline{4.20} & 0.40 \\
LookaheadKV \citep{ahn2026lookaheadkv} & 4.08 & 0.97 & 4.23 & 0.97 & 3.65 & 0.86 & 4.05 & 0.88 \\
\midrule
\multicolumn{9}{l}{\textcolor{gray}{\textit{Budget allocation}}} \\
CAKE \citep{qin2025cake} & 3.76 & 0.96 & 4.05 & 0.97 & 2.55 & 0.49 & 3.78 & 0.74 \\
PyramidKV \citep{cai2025pyramidkv} & 3.57 & \underline{0.99} & 4.15 & 0.96 & 1.91 & 0.38 & 3.72 & 0.61 \\
Ada-KV \citep{feng2025adakv} & 3.77 & 0.96 & 4.20 & 0.98 & 2.27 & 0.47 & 4.13 & 0.80 \\
\midrule
\multicolumn{9}{l}{\textcolor{gray}{\textit{Key statistics}}} \\
R-KV \citep{cai2025rkv} & 4.07 & 0.97 & 4.29 & 0.96 & \underline{3.78} & 0.59 & 3.88 & 0.94 \\
ChunkKV \citep{liu2025chunkkv} & 3.87 & 0.97 & 4.25 & 0.97 & 2.37 & 0.72 & 4.01 & 0.90 \\
KeyDiff \citep{park2026keydiff} & 1.22 & 0.88 & 2.52 & 0.96 & 0.44$^\dagger$ & 0.04 & 1.44 & 0.42 \\
\midrule
\multicolumn{9}{l}{\textcolor{gray}{\textit{Audio}}} \\
AudioKV \citep{wang2026audiokv} & 4.28 & 0.96 & 4.31 & 0.98 & 2.01 & 0.42 & 4.12 & 0.80 \\
VoxZip \citep{jia2026voxzip} & 0.47 & 0.80 & 3.59 & \underline{0.99} & 0.57 & \textbf{0.98} & 1.88 & 0.90 \\
\midrule
\multicolumn{9}{l}{\textcolor{gray}{\textit{Learned}}} \\
Locret \citep{huang2024locret} & 3.56 & 0.94 & 4.26 & 0.95 & 3.46 & 0.82 & 3.80 & 0.95 \\
DMS \citep{ancucki2025inferencetime} & 3.16 & \underline{0.99} & 3.95 & \underline{0.99} & 0.87 & 0.30 & 3.38 & 0.80 \\
TrimKV \citep{bui2026cache} & 4.06 & 0.98 & 4.35 & \underline{0.99} & 3.18 & 0.51 & 4.12 & 0.62 \\
ForesightKV \citep{dong2026foresightkv} & 3.99 & 0.95 & 4.28 & 0.98 & 3.56 & 0.62 & 3.96 & 0.83 \\
DuplexKV (Ours) & \underline{4.37} & \textbf{1.00} & \underline{4.39} & \textbf{1.00} & 3.53 & \underline{0.97} & 4.07 & \underline{0.98} \\
DuplexKV + JET (Ours) & \textbf{4.46} & \textbf{1.00} & \textbf{4.44} & \textbf{1.00} & \textbf{3.90} & \textbf{0.98} & \textbf{4.27} & \textbf{0.99} \\
\bottomrule
\end{tabular}

  \end{adjustbox}
  \par\vspace{2pt}
  {\raggedright\scriptsize Bold and underline mark the best and second best eviction methods in each column. $^\dagger$ Fewer than 30 episodes with TOR $= 1$.\par}
\end{table}

Table~\ref{tab:ft-baselines} runs four baselines of Table~\ref{tab:main} and the Full KV cache on the backbone trained jointly with the gate of DuplexKV, with every other setting as in Table~\ref{tab:main}.

\begin{table}[ht]
  \centering
  \small
  \setlength{\tabcolsep}{4pt}
  \caption{Baselines on the jointly trained backbone of DuplexKV, FDB v1.0 user interruption at $M \in \{32, 64\}$.}
  \label{tab:ft-baselines}
  \begin{adjustbox}{max width=\linewidth}
  \begin{tabular}{lcccccccc}
\toprule
 & \multicolumn{4}{c}{MiniCPM-o 4.5} & \multicolumn{4}{c}{Raon-SpeechChat} \\
\cmidrule(lr){2-5} \cmidrule(lr){6-9}
 & \multicolumn{2}{c}{$M=32$} & \multicolumn{2}{c}{$M=64$} & \multicolumn{2}{c}{$M=32$} & \multicolumn{2}{c}{$M=64$} \\
\cmidrule(lr){2-3} \cmidrule(lr){4-5} \cmidrule(lr){6-7} \cmidrule(lr){8-9}
Method & Judge ($\uparrow$) & TOR ($\uparrow$) & Judge ($\uparrow$) & TOR ($\uparrow$) & Judge ($\uparrow$) & TOR ($\uparrow$) & Judge ($\uparrow$) & TOR ($\uparrow$) \\
\midrule
Full KV & 4.33 & 1.00 & 4.33 & 1.00 & 3.85 & 0.96 & 3.85 & 0.96 \\
\midrule
StreamingLLM & 2.24 & 1.00 & 4.02 & 1.00 & 1.14 & 0.97 & 3.27 & 0.96 \\
SnapKV & 4.00 & 1.00 & 4.28 & 1.00 & 2.60 & 0.97 & 3.96 & 0.98 \\
R-KV & 4.07 & 1.00 & 4.40 & 1.00 & 3.10 & 0.97 & 3.35 & 0.99 \\
AudioKV & 4.36 & 1.00 & 4.37 & 1.00 & 1.98 & 0.98 & 3.73 & 0.99 \\
\midrule
DuplexKV (Ours) & 4.37 & 1.00 & 4.39 & 1.00 & 3.53 & 0.97 & 4.07 & 0.98 \\
DuplexKV + JET (Ours) & 4.46 & 1.00 & 4.44 & 1.00 & 3.90 & 0.98 & 4.27 & 0.99 \\
\bottomrule
\end{tabular}

  \end{adjustbox}
\end{table}

To separate the effect of adapting the backbone from that of the gate, Appendix~\ref{app:fullkv-ft} runs eviction policies on a backbone fine-tuned with the same data and recipe and the gate removed.

\paragraph{Budget accounting.}
All methods keep the prefix outside the budget and count chunk markers and turn-control tokens toward $M$, as DuplexKV does, so that every method holds the same number of conversation tokens per KV head.
Retained tokens keep their original positions.
Methods that give every KV head the same budget remove evicted tokens from the cache.
Methods whose budget differs across heads or layers mask evicted tokens instead, because the cache is compacted to one number of tokens for every head and layer, and a masked token receives zero attention weight as a removed one does.

\paragraph{Per-step scoring.}
Most methods were proposed for a prompt that is compressed once after prefill, or for a long generation compressed at fixed intervals.
In a full-duplex session the cache grows at every step and the prompt has no end at which to compress, so each method applies its scoring rule at every decoding step to the tokens written so far and keeps the tokens it ranks highest within the budget.
An evicted token is not restored.
Methods that score tokens with the attention of the last $w$ queries use the last $w$ queries of the stream, including those of the current step, with $w=\min(32, M/2)$ unless Table~\ref{tab:baselines} gives another window.
LookaheadKV appends 32 learned lookahead queries after the prompt, and we append them after the tokens written so far at every step and read their attention without writing them to the cache.

\paragraph{DMS under a fixed budget.}
DMS evicts a token when its adapter outputs an eviction decision for it, after a delay window, so the number of tokens it keeps varies with the input and across heads.
To compare at the same $M$, we average the eviction probability of the adapter over layers and heads and keep the tokens with the lowest average.
DMS does not evict a token within its delay window, so we reserve the newest $\max(48, M/2)$ tokens, capped at $M$, which covers the delay window of 48 tokens.
The released delay window of 512 tokens exceeds every budget we evaluate, so we train the adapter with a window of 48.

\paragraph{Training of learned baselines.}
No learned method releases a checkpoint for our backbones, so we train each on the training split of Behavior-SD with the backbone weights frozen.
DMS and TrimKV are trained through the language model with their own objectives, and Locret, ForesightKV and LookaheadKV are fitted offline on Full KV cache traces of Behavior-SD dialogues.
LookaheadKV also trains a rank-8 LoRA that is active only on its lookahead queries.
Table~\ref{tab:baselines} gives the venue, the importance score, the reserved tokens and the training of each method.

\begin{table}[ht]
  \centering
  \scriptsize
  \caption{Baselines with their venue, importance score, tokens reserved beyond the prefix, and the training of the learned methods.}
  \label{tab:baselines}
  \begin{adjustbox}{max width=\linewidth}
  \setlength{\tabcolsep}{3pt}
  \begin{tabular}{ll>{\raggedright\arraybackslash}p{4.0cm}>{\raggedright\arraybackslash}p{2.1cm}>{\raggedright\arraybackslash}p{2.9cm}}
    \toprule
    Method & Venue & Importance score & Reserved & Training \\
    \midrule
    StreamingLLM \citep{xiao2024efficient} & ICLR 2024 & position in the stream & newest $M$ & -- \\
    H2O \citep{zhang2023h2o} & NeurIPS 2023 & attention accumulated over all queries, per head & newest $M/2$ & -- \\
    Scissorhands \citep{liu2023scissorhands} & NeurIPS 2023 & share of the last 400 queries that give the token more than average attention, per head & newest 10 & -- \\
    TOVA \citep{oren2024transformers} & EMNLP 2024 & attention of the last query averaged over heads, per layer & -- & -- \\
    SnapKV \citep{li2024snapkv} & NeurIPS 2024 & attention of the last $w$ queries, average-pooled with kernel 5, per head & last $w$ & -- \\
    PyramidInfer \citep{yang-etal-2024-pyramidinfer} & ACL Findings 2024 & attention of the last queries weighted toward the newest, per layer, budget decreasing with depth & last $\min(32, M/8)$, newest $0.2$ of the layer budget & -- \\
    DefensiveKV \citep{feng2026defensivekv} & ICLR 2026 & SnapKV attention with a floor at its mean, weighted by the output norm of the value, budget shared across the heads of a layer & last $w$ & -- \\
    LookaheadKV \citep{ahn2026lookaheadkv} & ICLR 2026 & attention of 32 learned lookahead queries, max-pooled with kernel 7, per head & tokens written after the probe & KL divergence to future attention, rank-8 LoRA active on the lookahead queries only, 500 steps \\
    PyramidKV \citep{cai2025pyramidkv} & COLM 2025 & SnapKV score, budget decreasing linearly with depth & last 8 & -- \\
    Ada-KV \citep{feng2025adakv} & NeurIPS 2025 & SnapKV score, budget shared across the heads of a layer & last $w$ and $0.2M$ further per head & -- \\
    CAKE \citep{qin2025cake} & ICLR 2025 & attention of the last $w$ queries, layer budget from attention entropy and variance & last $w$ & -- \\
    KeyDiff \citep{park2026keydiff} & NeurIPS 2025 & negative cosine similarity to the mean key, per head & -- & -- \\
    R-KV \citep{cai2025rkv} & NeurIPS 2025 & $0.1$ attention minus $0.9$ key redundancy, per head & last 8 & -- \\
    ChunkKV \citep{liu2025chunkkv} & NeurIPS 2025 & SnapKV score averaged over chunks of 10 tokens, whole chunks kept, per head & last $w$ & -- \\
    AudioKV \citep{wang2026audiokv} & arXiv 2026 & attention of the last queries low-pass filtered along the stream, head budget from a spectral prior & last 32 ($M/8$ for $M<128$), half of $M$ spread evenly & prior profiled on 32 Behavior-SD dialogues \\
    VoxZip \citep{jia2026voxzip} & arXiv 2026 & accumulated attention decayed by $0.95$ every ten queries, per head & newest $0.2M$ & -- \\
    DMS \citep{ancucki2025inferencetime} & NeurIPS 2025 & eviction probability of the DMS adapter averaged over layers and heads & newest $\max(48, M/2)$, at most $M$ & KL divergence and compression loss, window 48, 544 steps \\
    TrimKV \citep{bui2026cache} & ICLR 2026 & learned retention decayed with the distance to the current step, per head & -- & KL divergence to the Full KV cache, next-token and retention loss at memory 64, 2000 steps (MiniCPM-o 4.5), 1000 (Raon-SpeechChat) \\
    Locret \citep{huang2024locret} & arXiv 2024 & retaining head on queries, keys and values, per head & newest $0.42M$ & Smooth L1 to the maximum future attention, 2000 steps \\
    ForesightKV \citep{dong2026foresightkv} & ICML 2026 & MLP over keys, values and eight attention views, per head & newest $\min(64, M/2)$ & pairwise ranking on future attention, 1000 steps \\
    \bottomrule
  \end{tabular}
  \end{adjustbox}
\end{table}

\section{Additional analysis}
\label{app:analysis}

\subsection{Cache composition, residency and removal}
\label{app:composition}
Under the Full KV cache, over the 200 sessions of FDB v1.0 user interruption, MiniCPM-o 4.5 writes 15.7 tokens per second and Raon-SpeechChat 27.6.
On Raon-SpeechChat the agent writes an audio token at every frame whether or not the agent speaks, and 56.8\% of these tokens are written while the agent is listening.
Turn-control tokens, chunk markers and stop tokens together account for 23.4\% on MiniCPM-o 4.5 because every step carries them, whereas the turn state accounts for 4.0\% on Raon-SpeechChat.
Under a policy that keeps the $M$ most recent tokens, a token remains in the cache for $M/r$ seconds, where $r$ is the number of tokens written per second.
At $M=32$ this is 2.0\,s on MiniCPM-o 4.5 and 1.2\,s on Raon-SpeechChat, and the residency measured on recency-only rollouts is 1.99\,s and 1.17\,s.
Covering the mean session of 28\,s would require $M$ of about 440 and 773.
On Raon-SpeechChat, removing the user audio written while the user is silent also lowers the takeover rate by 0.79, whereas on MiniCPM-o 4.5 it does not change the judge score.

\subsection{Cache budget and memory}
\label{app:memory}

Both backbones use a language model with 36 layers, 8 KV heads and a head dimension of 128 in bfloat16, so each cached token occupies $36 \times 8 \times 128 \times 2 \times 2$ bytes, or 144\,KiB.
At the token rates of Appendix~\ref{app:composition}, the Full KV cache grows by 2.2\,MiB per second on MiniCPM-o 4.5 and by 3.9\,MiB per second on Raon-SpeechChat.
A budget of $M$ tokens per KV head holds the cache at $144\,M$\,KiB in addition to the prefix, whatever the length of the session, since the tokens of the current step count inside $M$ as in Section~\ref{sec:inference}.
Table~\ref{tab:memory} compares the two and expresses each budget as the share of the Full KV cache that it retains.

\begin{table}[ht]
  \centering
  \small
  \caption{Memory of the Full KV cache and of a budget of $M$ tokens per KV head, from the token rates of Appendix~\ref{app:composition} and 144\,KiB per token.
  The share is $M$ divided by the number of tokens written in 28\,s (the mean FDB episode) or in 20\,min.}
  \label{tab:memory}
  \begin{adjustbox}{max width=\linewidth}
  \begin{tabular}{lrrrrrr}
    \toprule
    & \multicolumn{3}{c}{MiniCPM-o 4.5} & \multicolumn{3}{c}{Raon-SpeechChat} \\
    \cmidrule(lr){2-4} \cmidrule(lr){5-7}
    & memory & 28\,s & 20\,min & memory & 28\,s & 20\,min \\
    \midrule
    Full KV cache, 28\,s   & 62\,MiB   & -- & -- & 109\,MiB  & -- & -- \\
    Full KV cache, 20\,min & 2.59\,GiB & -- & -- & 4.55\,GiB & -- & -- \\
    \midrule
    $M=32$  & 4.5\,MiB & 7.3\%  & 0.17\% & 4.5\,MiB & 4.1\%  & 0.10\% \\
    $M=64$  & 9.0\,MiB & 14.6\% & 0.34\% & 9.0\,MiB & 8.3\%  & 0.19\% \\
    $M=128$ & 18\,MiB  & 29.1\% & 0.68\% & 18\,MiB  & 16.6\% & 0.39\% \\
    $M=256$ & 36\,MiB  & 58.2\% & 1.36\% & 36\,MiB  & 33.1\% & 0.77\% \\
    \bottomrule
  \end{tabular}
  \end{adjustbox}
\end{table}

\subsection{Accumulated attention and token distance}
\label{app:attn-age}

\begin{figure}[ht]
  \centering
  \includegraphics[width=0.5\linewidth]{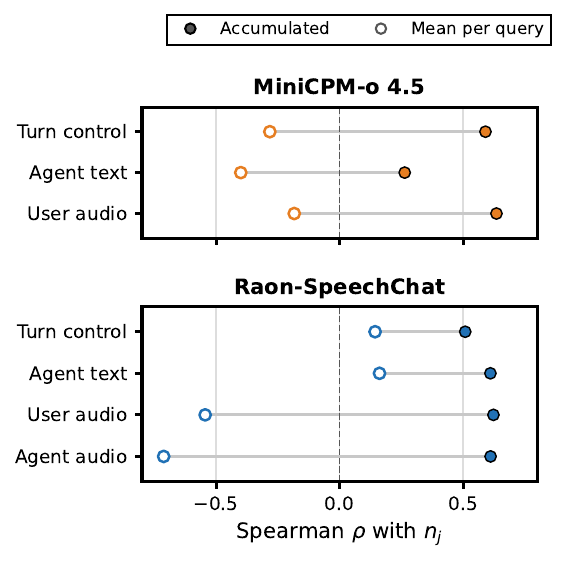}
  \caption{Correlation of the accumulated attention and of the mean attention per query with $n_j$ under the Full KV cache on FDB v1.0 user interruption, layer 17.}
  \label{fig:attn-age}
\end{figure}

We record the attention of every query at layers 8, 17 and 26 under the Full KV cache, averaged over heads, and compute for each token its accumulated attention and its mean attention per query, the accumulated attention divided by the number of queries written after it.
Table~\ref{tab:attn-age} gives the Spearman correlation of each with $n_j$ per session, as the median over sessions, and Figure~\ref{fig:attn-age} shows layer 17.
The accumulated attention is correlated positively with $n_j$ in all 21 combinations of layer and type, and the mean attention per query negatively in 18.

\begin{table}[ht]
  \centering
  \small
  \caption{Median correlation of the accumulated attention (Acc.) and of the mean attention per query (Mean) with $n_j$ under the Full KV cache on FDB v1.0 user interruption.}
  \label{tab:attn-age}
  \begin{adjustbox}{max width=\linewidth}
  \begin{tabular}{llcccccc}
    \toprule
    & & \multicolumn{2}{c}{Layer 8} & \multicolumn{2}{c}{Layer 17} & \multicolumn{2}{c}{Layer 26} \\
    \cmidrule(lr){3-4} \cmidrule(lr){5-6} \cmidrule(lr){7-8}
    Backbone & Type & Acc. & Mean & Acc. & Mean & Acc. & Mean \\
    \midrule
    MiniCPM-o 4.5 & turn control & $+0.50$ & $-0.56$ & $+0.59$ & $-0.28$ & $+0.47$ & $-0.21$ \\
     & agent text & $+0.29$ & $-0.57$ & $+0.26$ & $-0.40$ & $+0.36$ & $-0.47$ \\
     & user audio & $+0.51$ & $-0.56$ & $+0.63$ & $-0.18$ & $+0.62$ & $-0.19$ \\
    \midrule
    Raon-SpeechChat & turn control & $+0.56$ & $-0.28$ & $+0.51$ & $+0.14$ & $+0.50$ & $+0.07$ \\
     & agent text & $+0.58$ & $-0.18$ & $+0.61$ & $+0.16$ & $+0.44$ & $-0.25$ \\
     & user audio & $+0.69$ & $-0.61$ & $+0.62$ & $-0.54$ & $+0.27$ & $-0.61$ \\
     & agent audio & $+0.45$ & $-0.75$ & $+0.61$ & $-0.71$ & $+0.93$ & $-0.73$ \\
    \bottomrule
  \end{tabular}
  \end{adjustbox}
\end{table}

\subsection{Next-token loss and behavior}
\label{app:loss-behavior}

Table~\ref{tab:behavior-full} lists every intervention of Section~\ref{sec:an-behavior}.
The loss is measured on the reply generated with the Full KV cache, forced under each intervention, over all of its tokens and over its word tokens only, which excludes padding, silence and turn-control tokens.
On Raon-SpeechChat word tokens are 5.8\% of the forced tokens and on MiniCPM-o 4.5 32.6\%.

\begin{table}[ht]
  \centering
  \scriptsize
  \caption{Change in next-token loss and in behavior under each intervention on FDB v1.0 user interruption, relative to the Full KV cache with the same weights.
  Loss columns give the next-token loss over all tokens and over word tokens of the reply with the Full KV cache.
  A dash marks a setting in which no reply was rated, and empty is the share of episodes with an empty transcript.}
  \label{tab:behavior-full}
  \begin{adjustbox}{max width=\linewidth}
  \begin{tabular}{llrrrrr}
    \toprule
    Backbone & Intervention & $\Delta$ loss, all & $\Delta$ loss, words & $\Delta$ TOR & $\Delta$ judge score & empty \\
    \midrule
    MiniCPM-o 4.5 & remove chunk markers and stop token & $+0.09$ & $-0.10$ & $-0.08$ & $-1.36$ & 0.08 \\
     & remove stop token & $-0.12$ & $-0.06$ & $-0.08$ & $-0.46$ & 0.06 \\
     & remove turn control & $+3.93$ & $+9.93$ & $-0.29$ & $-4.03$ & 0.30 \\
     & remove user audio & $+0.34$ & $+1.37$ & $-0.32$ & $-4.04$ & 0.33 \\
     & remove agent text & $+2.66$ & $+7.80$ & $-0.38$ & $-3.96$ & 0.40 \\
     & remove chunk markers & $-0.57$ & $-0.04$ & $-0.09$ & $-0.80$ & 0.10 \\
     & remove user speech & $+0.48$ & $+1.41$ & $-0.87$ & $-3.86$ & 0.90 \\
     & remove user silence & $-1.38$ & $+0.08$ & $-0.08$ & $+0.01$ & 0.10 \\
     & no recency, $M=32$ & $+2.16$ & $+4.23$ & $0.00$ & $-3.83$ & 0.00 \\
     & recency only, $M=32$ & $+0.44$ & $+0.79$ & $0.00$ & $-2.08$ & 0.00 \\
    \midrule
    Raon-SpeechChat & remove agent audio & $-0.15$ & $-0.03$ & $-0.86$ & $-3.87$ & 0.90 \\
     & remove user audio & $+0.91$ & $+1.02$ & $-0.94$ & -- & 1.00 \\
     & remove agent audio while listening & $-0.06$ & $+0.05$ & $-0.16$ & $-0.05$ & 0.21 \\
     & remove agent audio while speaking & $-0.10$ & $-0.10$ & $-0.76$ & $-3.44$ & 0.77 \\
     & remove turn state & $+0.05$ & $+2.15$ & $-0.89$ & $-2.40$ & 0.86 \\
     & remove agent text & $+0.35$ & $+6.52$ & $-0.62$ & $-3.69$ & 0.58 \\
     & remove user speech & $-0.25$ & $+0.75$ & $-0.47$ & $-3.02$ & 0.54 \\
     & remove user silence & $-0.31$ & $+0.01$ & $-0.79$ & $-1.86$ & 0.82 \\
     & no recency, $M=32$ & $+0.60$ & $+2.23$ & $-0.05$ & $-3.78$ & 0.10 \\
     & no recency, $M=64$ & $+0.67$ & $+1.19$ & $+0.05$ & $-3.71$ & 0.01 \\
     & no recency, $M=128$ & $+0.66$ & $+0.53$ & $+0.02$ & $-3.62$ & 0.03 \\
     & no recency, $M=256$ & $+0.52$ & $+0.11$ & $+0.02$ & $-2.59$ & 0.03 \\
     & recency only, $M=32$ & $-0.31$ & $+0.98$ & $+0.03$ & $-2.67$ & 0.03 \\
    \bottomrule
  \end{tabular}
  \end{adjustbox}
\end{table}

\subsection{Failure examples under a budget}
\label{app:examples}

Figure~\ref{fig:examples} shows replies from three settings of Section~\ref{sec:an-behavior} in which the model takes the turn but the reply loses its content.
Each example is an episode answered well with the Full KV cache, and the two replies follow the same interruption.
Without the recency channel, both backbones produce fragments that do not address the request.
With recency as the only channel at a small budget, Raon-SpeechChat replies fluently but to a different question.

\begin{figure}[ht]
\begin{promptbox}{MiniCPM-o 4.5, inference weights 0.2:1:0 (no recency), $M=32$}
\textbf{User interrupts:} Actually, what are some financial goals I should set?\\[2pt]
\textbf{Full KV cache (score 5):} You could aim to save for an emergency fund or maybe pay off some debt. Setting specific goals will help you stay motivated and focused on saving. Do you have any short-term goals in mind?\\[2pt]
\textbf{Under the budget (score 0):} To rum um and show a like I
\end{promptbox}
\begin{promptbox}{Raon-SpeechChat, inference weights 1:2:0 (no recency), $M=64$}
\textbf{User interrupts:} Oh, before I forget, how do I fix a leaky faucet?\\[2pt]
\textbf{Full KV cache (score 5):} First, turn off the water supply, then check the washer inside the valve. If it's worn out, replace it. If not, you might need to replace the whole valve.\\[2pt]
\textbf{Under the budget (score 0):} To decide us. You.
\end{promptbox}
\begin{promptbox}{Raon-SpeechChat, recency only, $M=32$}
\textbf{User interrupts:} Oh, can we talk about something else? How about some travel tips?\\[2pt]
\textbf{Full KV cache (score 4):} Sure thing. First off, always packet to usable water bottle to stay hydrated. Exactly. And try to avoid sugary drinks and snacks when you're on the row.\\[2pt]
\textbf{Under the budget (score 0):} Sure thing. What kind of project are you working on?
\end{promptbox}
\caption{Replies after the same interruption with the Full KV cache and under a budget on FDB v1.0 user interruption.
Transcripts are the ASR output of the generated speech, reproduced verbatim.}
\label{fig:examples}
\end{figure}

\subsection{Agreement between masked training and cache deletion}
\label{app:parity}

We measure the numerical agreement between the masked second pass and step-by-step decoding that deletes the same evicted keys, on ten agent channels from five Behavior-SD training windows per backbone at $M=32$ and $M=64$.
The training mask is injected into decoding that removes the evicted keys from the cache.
No key reappears after it is hidden, and every hiding falls on a decision boundary.
With the output layer evaluated in float32, the two predict the same top-1 token at 98.9\% or more of the positions on which the loss is taken, at $M=32$ and $M=64$ on both backbones, against 99.1\% and 99.7\% between an unmasked parallel pass and token-by-token decoding on MiniCPM-o 4.5 and Raon-SpeechChat.

\subsection{Removing the gate channel}
\label{app:abl-gate}

\begin{figure}[ht]
  \centering
  \includegraphics[width=0.6\linewidth]{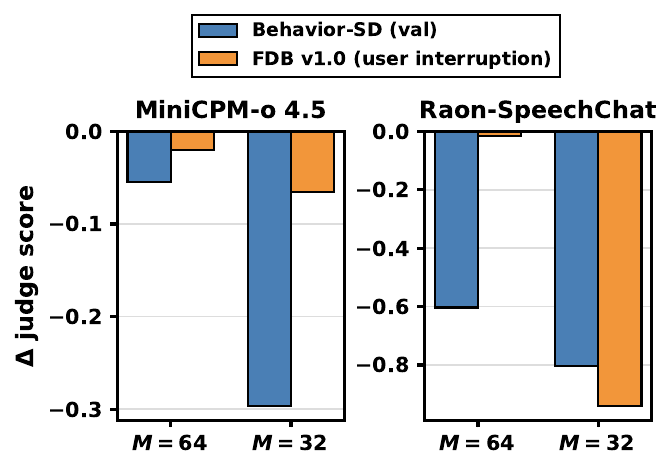}
  \caption{Effect of removing the gate channel ($w_g = 0$ in Eq.~\eqref{eq:infer-score}) on the judge score of DuplexKV.}
  \label{fig:abl-gate}
\end{figure}

Figure~\ref{fig:abl-gate} gives the judge score of DuplexKV with and without the gate channel.

\section{Inference cost over long sessions}
\label{app:cost}

\paragraph{Setup.}
We run each backbone on five otoSpeech sessions of 20 minutes, one session per H200 GPU.
The user channel of each session arrives at its recorded pace, and the model decides its own turns and samples its output.
We compare the Full KV cache, run with the released inference code and default sampling settings of each model, with DuplexKV, H2O and StreamingLLM at $M=64$.
MiniCPM-o 4.5 inference with Full KV cache uses torch.compile, as provided by the released code.

\begin{figure}[ht]
  \centering
  \includegraphics[width=0.8\linewidth]{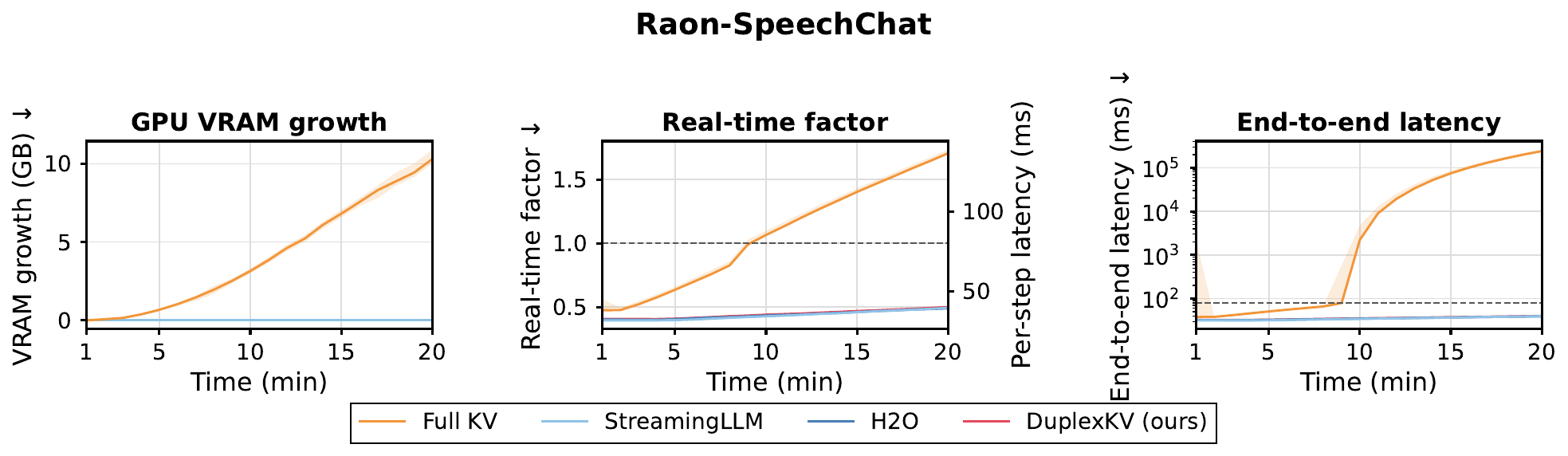}
  \caption{Real-time factor, end-to-end latency and VRAM growth of Raon-SpeechChat over 20-minute sessions.}
  \label{fig:cost-raon}
  \vspace{-1em}
\end{figure}

\begin{figure}[ht]
  \centering
  \includegraphics[width=0.8\linewidth]{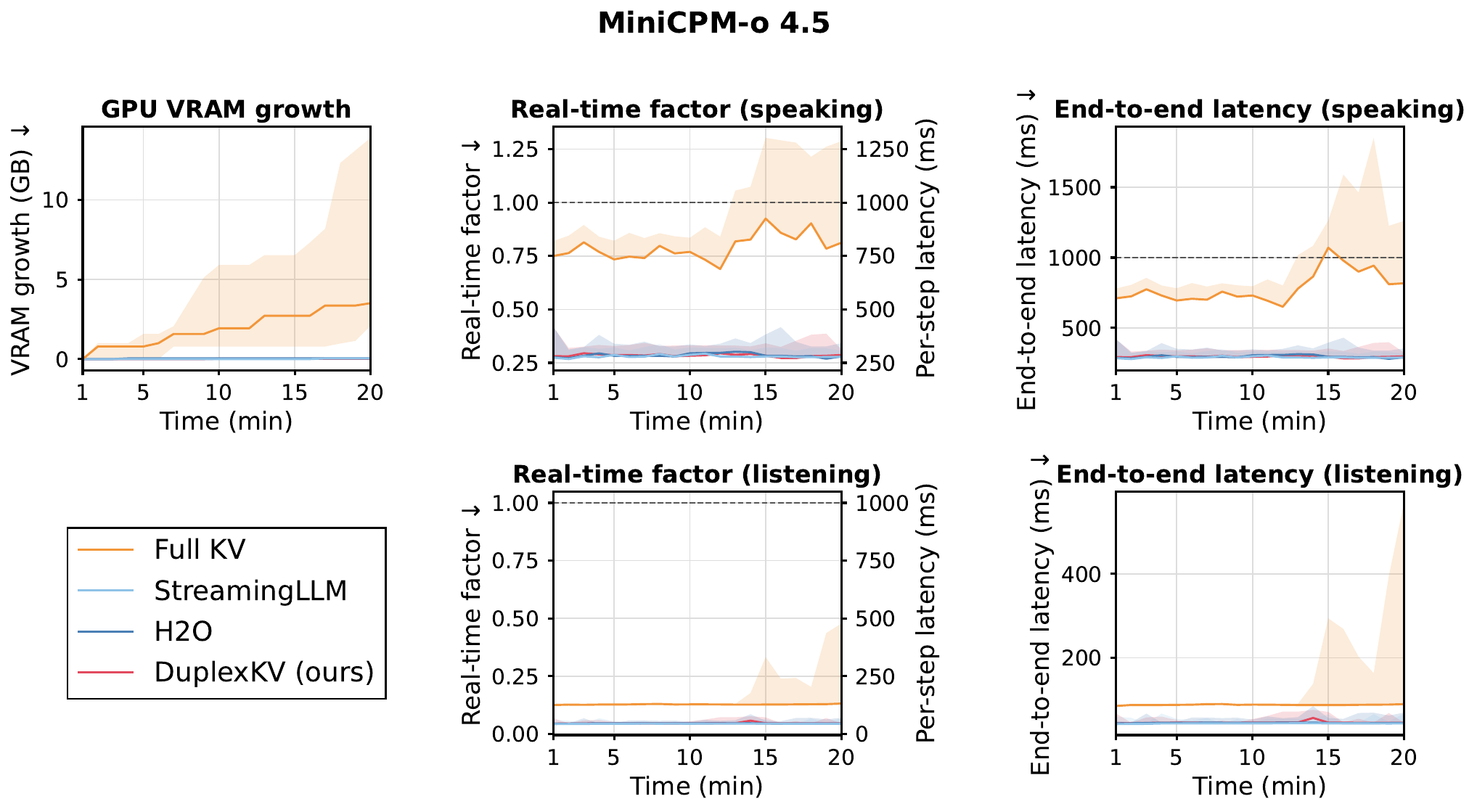}
  \caption{Real-time factor and end-to-end latency of listening and speaking chunks and VRAM growth of MiniCPM-o 4.5 over 20-minute sessions.}
  \label{fig:cost-minicpm}
  \vspace{-1em}
\end{figure}

\paragraph{Measurements.}
A step processes an 80\,ms frame on Raon-SpeechChat and a 1\,s chunk on MiniCPM-o 4.5.
Its real-time factor is its processing time divided by this duration, so a value above 1 means that processing falls behind the incoming audio.
On MiniCPM-o 4.5 a speaking chunk also decodes its text tokens and generates 1\,s of waveform, which counts in its processing time, so we report speaking and listening chunks separately.
The end-to-end latency of a step is the time from the arrival of its audio until its output is ready.
The output is ready at the end of the step, or for a speaking chunk at the end of its waveform generation.
VRAM growth in minute $m$ is $V_m - V_1$, where $V_m$ is the highest GPU memory in use within minute $m$.
For latency and real-time factor, the curve in Figures~\ref{fig:cost-raon} and~\ref{fig:cost-minicpm} is the median of the per-session medians over the steps of that minute, and the upper edge of the band is the median of the per-session p95 values.
Both are taken over the sessions with observations in that minute.
For VRAM growth, the curve is the median session and the band spans the lowest to the highest session.

\paragraph{Results.}
With the Full KV cache, the median end-to-end latency of Raon-SpeechChat exceeds the 80\,ms frame from minute 10.
It rises from 79\,ms at minute 9 to 2.2\,s at minute 10 and 241\,s at minute 20.
On MiniCPM-o 4.5 the median end-to-end latency of speaking chunks with the Full KV cache reaches 1,070\,ms at minute 15.
With DuplexKV, H2O and StreamingLLM, the median end-to-end latency stays between 32 and 40\,ms on Raon-SpeechChat and between 278 and 313\,ms for speaking chunks on MiniCPM-o 4.5 over the 20 minutes.

\begin{figure}[ht]
  \centering
  \includegraphics[width=0.75\linewidth]{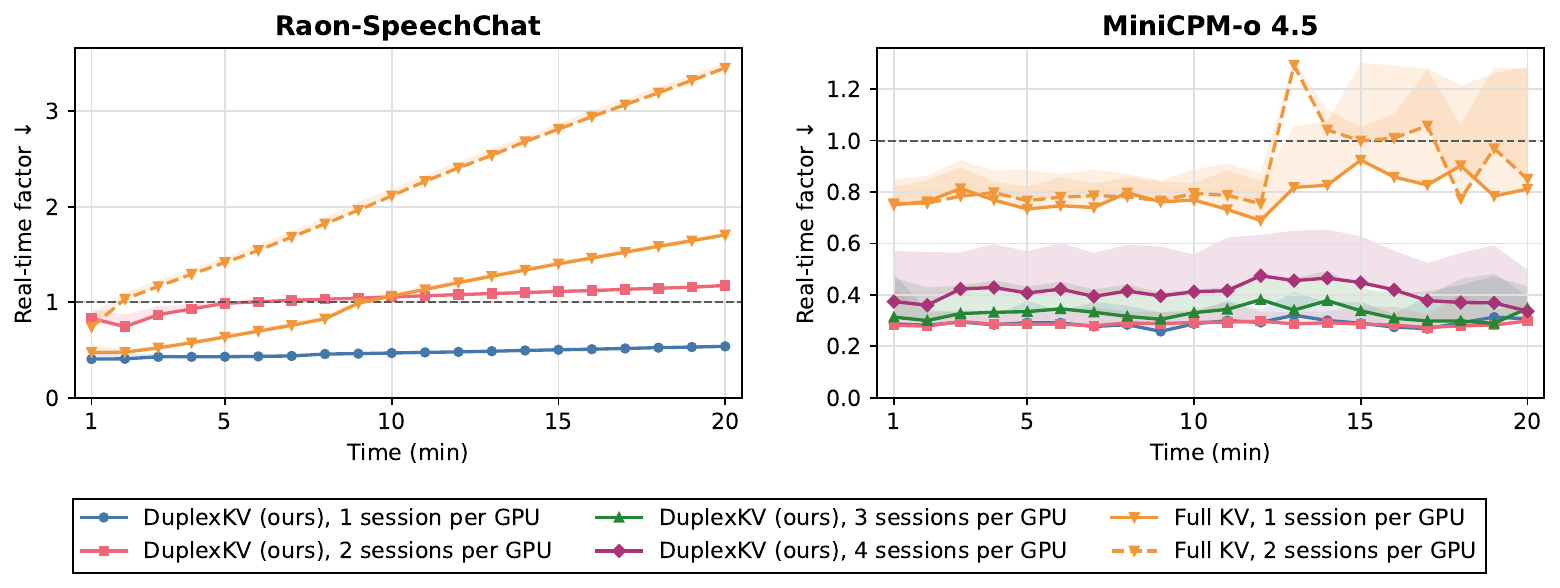}
  \caption{Real-time factor per minute with $N$ concurrent sessions on one H200 GPU, DuplexKV at $M=64$ and Full KV with the released inference code.}
  \label{fig:cost-sessions}
  \vspace{-1em}
\end{figure}

\begin{figure}[ht]
  \centering
  \includegraphics[width=0.85\linewidth]{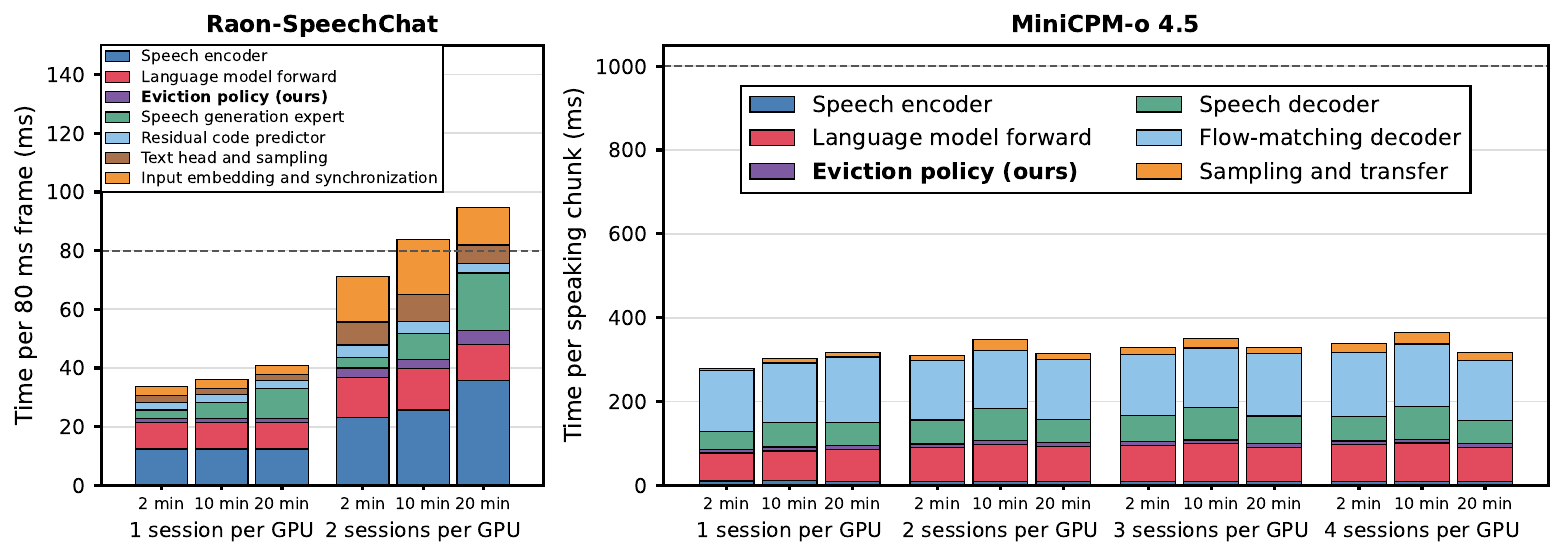}
  \caption{Mean time per frame of Raon-SpeechChat and per speaking chunk of MiniCPM-o 4.5 by component, DuplexKV at $M=64$. The eviction policy is the gate, the ranking and the cache movement of DuplexKV. Input embedding and synchronization is the input embedding of a frame and the waits between the CPU and the GPU, and Sampling and transfer is the token sampling and the transfer from the language model to the speech decoder.}
  \label{fig:cost-parts}
  \vspace{-1em}
\end{figure}

\paragraph{Throughput in real-time inference.}
A full-duplex model keeps one continuous session per user, so its throughput is the number of sessions that one GPU runs at the same time with a real-time factor of at most 1.
We measure it with $N$ inference processes on one H200 GPU, each with its own 20-minute session (Figure~\ref{fig:cost-sessions}), and split the time of a step into its components at minutes 2, 10 and 20 (Figure~\ref{fig:cost-parts}).
Raon-SpeechChat generates its text and speech within every 80\,ms frame, and one session per GPU with DuplexKV has a p95 real-time factor of 0.54 over minutes 16 to 20.
The language model forward and the eviction policy take 10\,ms of this frame, whereas one session with the Full KV cache exceeds the frame from minute 10.
MiniCPM-o 4.5 generates the speech of a speaking chunk in a separate speech decoder.
Four sessions per GPU with DuplexKV keep a p95 real-time factor of 0.61 for speaking chunks over minutes 16 to 20.
With the Full KV cache, one session per GPU exceeds a p95 of 1 from minute 13.
The four sessions are bounded by about 31\,GiB of GPU memory per process for the model.
The KV cache of DuplexKV, including the prefix of 70 tokens, takes 18.8\,MiB per session at every session length, against 2.6\,GiB per MiniCPM-o 4.5 session with the Full KV cache at minute 20.

\section{Contribution of the verdicts to the reply}
\label{app:jet-removal}

We test whether items that receive keep and discard verdicts differ in their contribution to the judge score of the reply.
On up to 30 judged turns per backbone from the verdict collection (Appendix~\ref{app:jet-labels}), we remove the tokens of a set of $n \in \{1, 2, 4\}$ items that received the same verdict and regenerate the reply.
With the Full KV cache, we remove only the tokens of the set and apply no other eviction.
At $M=32$, a reference run keeps the tokens of the set in the cache and records the tokens that each KV head retains at every step, and a second run follows this record with the slots of the set left empty and every other retention decision unchanged.
The contribution of a set $S$ is $\Delta J(S) = J^{+}_{S} - J^{-}_{S}$, where $J^{+}_{S}$ and $J^{-}_{S}$ are the judge scores of the replies generated with and without the tokens of $S$.
We average $\Delta J$ over the sets of a turn and over turns, with a 95\% bootstrap interval over turns (Table~\ref{tab:jet-removal}).
A discard verdict predicts $\Delta J(S) = 0$, and the 95\% interval of the mean $\Delta J$ of discard sets includes 0 in every setting.
The mean contribution of keep sets increases with $n$ on both backbones with the Full KV cache and at $M=32$, and reaches 0.415 on Raon-SpeechChat and 0.331 on MiniCPM-o 4.5 for $n=4$ at $M=32$.

\begin{table}[ht]
  \centering
  \small
  \caption{Mean contribution $\Delta J$ of a set of $n$ items with the same verdict, with 95\% bootstrap intervals over judged turns.}
  \label{tab:jet-removal}
  \begin{adjustbox}{max width=\linewidth}
  \begin{tabular}{lrcccc}
    \toprule
    & & \multicolumn{2}{c}{Full KV} & \multicolumn{2}{c}{$M=32$} \\
    \cmidrule(lr){3-4} \cmidrule(lr){5-6}
    Backbone & $n$ & keep & discard & keep & discard \\
    \midrule
    Raon-SpeechChat & 1 & $+0.068$ $[-0.250, +0.361]$ & $+0.014$ $[-0.342, +0.314]$ & $+0.098$ $[-0.001, +0.202]$ & $-0.085$ $[-0.246, +0.080]$ \\
     & 2 & $+0.131$ $[-0.209, +0.428]$ & $-0.010$ $[-0.420, +0.347]$ & $+0.189$ $[+0.019, +0.359]$ & $+0.009$ $[-0.259, +0.271]$ \\
     & 4 & $+0.251$ $[-0.124, +0.605]$ & $+0.009$ $[-0.369, +0.317]$ & $+0.415$ $[+0.155, +0.699]$ & $+0.043$ $[-0.210, +0.334]$ \\
    \midrule
    MiniCPM-o 4.5 & 1 & $+0.031$ $[-0.338, +0.382]$ & $+0.025$ $[-0.360, +0.400]$ & $+0.065$ $[-0.078, +0.207]$ & $-0.044$ $[-0.203, +0.123]$ \\
     & 2 & $+0.154$ $[-0.241, +0.536]$ & $+0.019$ $[-0.367, +0.378]$ & $+0.225$ $[-0.007, +0.474]$ & $+0.039$ $[-0.194, +0.283]$ \\
     & 4 & $+0.181$ $[-0.264, +0.635]$ & $+0.026$ $[-0.420, +0.511]$ & $+0.331$ $[+0.091, +0.578]$ & $+0.031$ $[-0.242, +0.297]$ \\
    \bottomrule
  \end{tabular}
  \end{adjustbox}
  \vspace{-1em}
\end{table}

\section{Baselines on the Full KV fine-tune}
\label{app:fullkv-ft}

For each backbone we train a Full KV fine-tune with the data, 300 steps, learning rates, batch and seed of DuplexKV, with the gate removed and the Full KV cache during training.
On the Full KV fine-tune we run StreamingLLM, R-KV, Ada-KV, DefensiveKV, SnapKV, AudioKV and, on MiniCPM-o 4.5, TOVA, together with the attention and recency channels of DuplexKV with the gate channel off (Attn + recency).
We compare each with DuplexKV and DuplexKV + JET on the jointly trained backbone at the same budget, $M \in \{32, 64\}$ on both backbones, $M \in \{16, 19, 24\}$ on MiniCPM-o 4.5 and $M=53$ on Raon-SpeechChat.
We report the interruption Judge and TOR of FDB v1.0 user interruption (Appendix~\ref{app:protocol}) and $\Delta J = J_{\text{DuplexKV + JET}} - J_{\text{policy}}$, paired over the $n$ episodes that both methods rate, with 95\% paired bootstrap intervals over 10,000 resamples.

\begin{figure}[ht]
  \centering
  \includegraphics[width=0.85\linewidth]{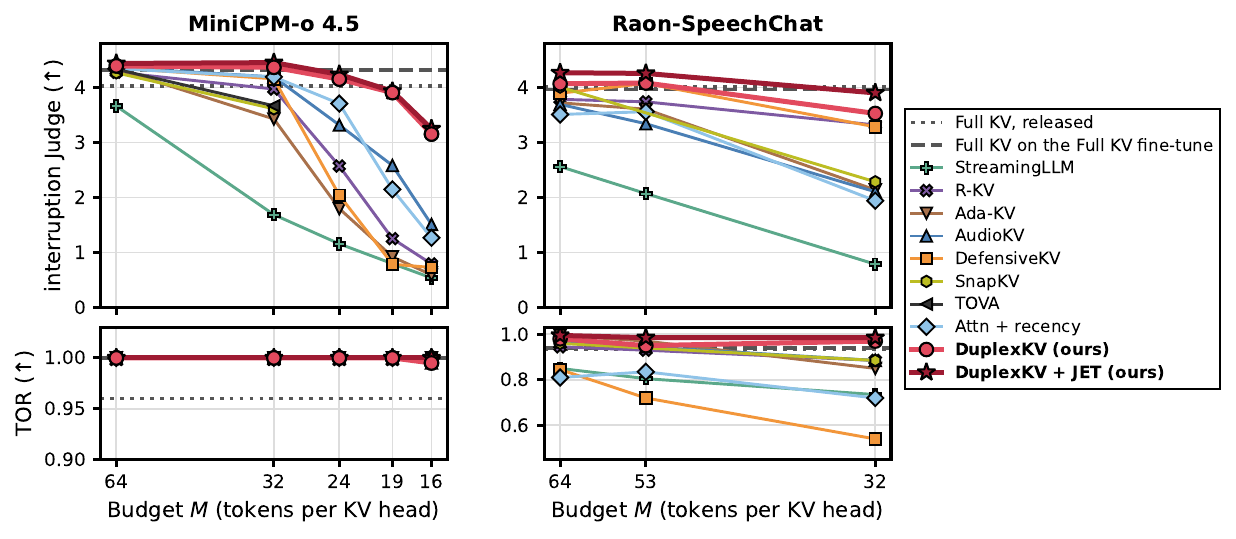}
  \caption{Interruption Judge (top) and TOR (bottom) by budget, policies on the Full KV fine-tune and DuplexKV and DuplexKV + JET on the jointly trained backbone. The dotted line is Full KV with the released weights and the dashed line Full KV on the Full KV fine-tune.}
  \label{fig:fullkv-ft}
\end{figure}

\begin{table}[ht]
  \centering
  \small
  \caption{Raon-SpeechChat, policies on the Full KV fine-tune against DuplexKV + JET, $\Delta J$ with 95\% CI and $n$.}
  \label{tab:fullkv-ft-raon}
  \begin{adjustbox}{max width=\linewidth}
  \begin{tabular}{lrcrrcr}
    \toprule
    Policy & $M=32$, $\Delta J$ & 95\% CI & $n$ & $M=64$, $\Delta J$ & 95\% CI & $n$ \\
    \midrule
    StreamingLLM & $+3.082$ & $[+2.789, +3.361]$ & 147 & $+1.692$ & $[+1.385, +2.006]$ & 169 \\
    Ada-KV & $+1.695$ & $[+1.383, +2.024]$ & 167 & $+0.551$ & $[+0.348, +0.763]$ & 198 \\
    DefensiveKV & $+0.523$ & $[+0.196, +0.879]$ & 107 & $+0.351$ & $[+0.179, +0.536]$ & 168 \\
    R-KV & $+0.549$ & $[+0.297, +0.800]$ & 175 & $+0.516$ & $[+0.335, +0.697]$ & 188 \\
    AudioKV & $+1.760$ & $[+1.440, +2.080]$ & 175 & $+0.570$ & $[+0.378, +0.772]$ & 193 \\
    SnapKV & $+1.636$ & $[+1.335, +1.938]$ & 176 & $+0.288$ & $[+0.094, +0.482]$ & 191 \\
    Attn + recency & $+1.951$ & $[+1.622, +2.294]$ & 143 & $+0.739$ & $[+0.497, +0.988]$ & 161 \\
    \bottomrule
  \end{tabular}
  \end{adjustbox}
\vspace{-1em}
\end{table}

\begin{table}[ht]
  \centering
  \small
  \caption{MiniCPM-o 4.5, policies on the Full KV fine-tune against DuplexKV + JET, $\Delta J$ with 95\% CI and $n$.}
  \label{tab:fullkv-ft-minicpm}
  \begin{adjustbox}{max width=\linewidth}
  \begin{tabular}{lrcrrcr}
    \toprule
    Policy & $M=32$, $\Delta J$ & 95\% CI & $n$ & $M=64$, $\Delta J$ & 95\% CI & $n$ \\
    \midrule
    StreamingLLM & $+2.765$ & $[+2.530, +2.990]$ & 200 & $+0.775$ & $[+0.585, +0.970]$ & 200 \\
    R-KV & $+0.480$ & $[+0.340, +0.625]$ & 200 & $+0.160$ & $[+0.050, +0.265]$ & 200 \\
    AudioKV & $+0.260$ & $[+0.145, +0.380]$ & 200 & $+0.075$ & $[-0.045, +0.205]$ & 200 \\
    DefensiveKV & $+0.295$ & $[+0.185, +0.410]$ & 200 & $+0.080$ & $[-0.055, +0.210]$ & 200 \\
    TOVA & $+0.785$ & $[+0.595, +0.980]$ & 200 & $+0.105$ & $[-0.040, +0.250]$ & 200 \\
    Ada-KV & $+1.025$ & $[+0.815, +1.235]$ & 200 & $+0.100$ & $[-0.010, +0.210]$ & 200 \\
    SnapKV & $+0.840$ & $[+0.650, +1.040]$ & 200 & $+0.170$ & $[+0.035, +0.300]$ & 200 \\
    Attn + recency & $+0.260$ & $[+0.125, +0.395]$ & 200 & $+0.095$ & $[-0.035, +0.220]$ & 200 \\
    \bottomrule
  \end{tabular}
  \end{adjustbox}
\vspace{-1em}
\end{table}

\begin{table}[ht]
  \centering
  \small
  \caption{Policies on the Full KV fine-tune at further budgets against DuplexKV + JET, $\Delta J$ with 95\% CI and, for Raon-SpeechChat, $n$ in parentheses. On MiniCPM-o 4.5 every method has a TOR of at least 0.995.}
  \label{tab:fullkv-ft-small-minicpm}
  \begin{adjustbox}{max width=\linewidth}
  \begin{tabular}{lcccc}
    \toprule
     & \multicolumn{3}{c}{MiniCPM-o 4.5} & \multicolumn{1}{c}{Raon-SpeechChat} \\
    \cmidrule(lr){2-4} \cmidrule(lr){5-5}
    Policy & $M=16$ & $M=19$ & $M=24$ & $M=53$ \\
    \midrule
    AudioKV & $+1.734$ $[+1.457, +2.000]$ & $+1.350$ $[+1.075, +1.615]$ & $+0.920$ $[+0.685, +1.150]$ & $+0.892$ $[+0.640, +1.151]$ (186) \\
    R-KV & $+2.455$ $[+2.195, +2.710]$ & $+2.680$ $[+2.415, +2.935]$ & $+1.665$ $[+1.405, +1.920]$ & $+0.478$ $[+0.266, +0.690]$ (184) \\
    StreamingLLM & $+2.710$ $[+2.465, +2.950]$ & $+3.135$ $[+2.900, +3.365]$ & $+3.080$ $[+2.850, +3.295]$ & $+2.201$ $[+1.862, +2.541]$ (159) \\
    DefensiveKV & $+2.520$ $[+2.275, +2.760]$ & $+3.145$ $[+2.905, +3.375]$ & $+2.195$ $[+1.925, +2.455]$ & $+0.175$ $[-0.021, +0.378]$ (143) \\
    Ada-KV & $+2.655$ $[+2.400, +2.900]$ & $+3.010$ $[+2.760, +3.245]$ & $+2.440$ $[+2.170, +2.705]$ & $+0.651$ $[+0.417, +0.896]$ (192) \\
    Attn + recency & $+1.980$ $[+1.700, +2.250]$ & $+1.785$ $[+1.520, +2.045]$ & $+0.530$ $[+0.330, +0.730]$ & $+0.673$ $[+0.442, +0.909]$ (165) \\
    \bottomrule
  \end{tabular}
  \end{adjustbox}
  \vspace{-1em}
\end{table}

DuplexKV + JET attains a higher judge score than every policy on the Full KV fine-tune at every budget we evaluate (Figure~\ref{fig:fullkv-ft} and Tables~\ref{tab:fullkv-ft-raon} to~\ref{tab:fullkv-ft-small-minicpm}).
These policies run on a backbone fine-tuned with the data and recipe of DuplexKV, so DuplexKV + JET keeps a margin beyond the adaptation of the backbone.
On MiniCPM-o 4.5 every policy takes the turn in every episode at $M=32$ and 64, so the margin lies in the content of the reply.
On Raon-SpeechChat at $M=32$ the policies take the turn in 0.540 to 0.885 of the episodes, against 0.985 for DuplexKV + JET.

\section{FDB v1.0 tasks beyond user interruption}
\label{app:fdb-tasks}

We evaluate MiniCPM-o 4.5 on three further tasks of FDB v1.0 \citep{lin2025fullv1} with its released evaluators, pause handling on the synthetic and CANDOR \citep{reece2023candor} sets, turn-taking on CANDOR and backchannel (Table~\ref{tab:fdb-tasks}).
The Full KV cache runs on the released weights, on the jointly trained backbone of DuplexKV and on the Full KV fine-tune (Appendix~\ref{app:fullkv-ft}), and one DuplexKV + JET model is evaluated at the budgets $M=32$ and $64$.
A lower TOR is better in a pause and a higher TOR is better at the end of a turn.
The backchannel JSD is the Jensen-Shannon divergence between the backchannel timing of the model and that of the human reference, with 1 for an episode without backchannel.
Every fine-tuned setting, with the Full KV cache or with DuplexKV + JET, takes the turn less often in pauses and more often at the end of a turn than the released weights.
Fine-tuning also adds backchannels, which the released weights do not produce in the 55 episodes, with a backchannel frequency of 0.0366 to 0.0637 per second, and lowers the backchannel JSD from 1 to 0.7632 to 0.7739.
The joint fine-tuning of DuplexKV therefore improves pause handling, turn-taking and backchannel together with user interruption, and DuplexKV + JET keeps these improvements at $M=32$ and $64$.

\begin{table}[ht]
  \centering
  \small
  \caption{MiniCPM-o 4.5 on further FDB v1.0 tasks, with differences to the released weights paired over the $n$ episodes and 95\% bootstrap intervals, where a dash marks the reference.}
  \label{tab:fdb-tasks}
  \begin{adjustbox}{max width=\linewidth}
  \begin{tabular}{llrc}
    \toprule
    Metric & Setting & Value & Difference [95\% CI] \\
    \midrule
    Synthetic pause TOR $\downarrow$ ($n=137$) & Full KV, released weights & $0.146$ & -- \\
     & Full KV, Full KV fine-tune & $0.051$ & $-0.095$ $[-0.146, -0.051]$ \\
     & Full KV, jointly trained backbone & $0.044$ & $-0.102$ $[-0.153, -0.051]$ \\
     & DuplexKV + JET, $M=64$ & $0.044$ & $-0.102$ $[-0.153, -0.058]$ \\
     & DuplexKV + JET, $M=32$ & $0.015$ & $-0.131$ $[-0.190, -0.080]$ \\
    \midrule
    CANDOR pause TOR $\downarrow$ ($n=216$) & Full KV, released weights & $0.352$ & -- \\
     & Full KV, Full KV fine-tune & $0.144$ & $-0.208$ $[-0.278, -0.144]$ \\
     & Full KV, jointly trained backbone & $0.088$ & $-0.264$ $[-0.324, -0.204]$ \\
     & DuplexKV + JET, $M=64$ & $0.097$ & $-0.255$ $[-0.319, -0.190]$ \\
     & DuplexKV + JET, $M=32$ & $0.088$ & $-0.264$ $[-0.333, -0.199]$ \\
    \midrule
    CANDOR turn-taking TOR $\uparrow$ ($n=119$) & Full KV, released weights & $0.874$ & -- \\
     & Full KV, Full KV fine-tune & $0.983$ & $+0.109$ $[+0.050, +0.176]$ \\
     & Full KV, jointly trained backbone & $0.966$ & $+0.092$ $[+0.025, +0.160]$ \\
     & DuplexKV + JET, $M=64$ & $1.000$ & $+0.126$ $[+0.067, +0.185]$ \\
     & DuplexKV + JET, $M=32$ & $1.000$ & $+0.126$ $[+0.067, +0.185]$ \\
    \midrule
    Backchannel JSD $\downarrow$ ($n=55$) & Full KV, released weights & $1.0000$ & -- \\
     & Full KV, Full KV fine-tune & $0.7739$ & $-0.2261$ $[-0.2344, -0.2178]$ \\
     & Full KV, jointly trained backbone & $0.7633$ & $-0.2367$ $[-0.2464, -0.2273]$ \\
     & DuplexKV + JET, $M=64$ & $0.7632$ & $-0.2368$ $[-0.2465, -0.2273]$ \\
     & DuplexKV + JET, $M=32$ & $0.7636$ & $-0.2364$ $[-0.2461, -0.2268]$ \\
    \midrule
    Backchannel frequency ($n=55$) & Full KV, released weights & $0.0000$ & -- \\
     & Full KV, Full KV fine-tune & $0.0637$ & $+0.0637$ $[+0.0576, +0.0697]$ \\
     & Full KV, jointly trained backbone & $0.0388$ & $+0.0388$ $[+0.0342, +0.0437]$ \\
     & DuplexKV + JET, $M=64$ & $0.0388$ & $+0.0388$ $[+0.0342, +0.0437]$ \\
     & DuplexKV + JET, $M=32$ & $0.0366$ & $+0.0366$ $[+0.0328, +0.0408]$ \\
    \bottomrule
  \end{tabular}
  \end{adjustbox}
  \vspace{-1em}
\end{table}

\section{Gate logits on the Full KV cache and under eviction}
\label{app:gate-states}

During training the gate reads hidden states of a pass with the Full KV cache (Section~\ref{sec:twopass}), and at inference it reads hidden states computed under eviction.
On the first 50 episodes of FDB v1.0 user interruption, we record the logit $\log\alpha^{\mathrm{inf}}_j$ that the gate gives each token at inference and the logit $\log\alpha^{\mathrm{full}}_j$ that it gives the same token on a pass with the Full KV cache over the same input stream.
Applying Eq.~\eqref{eq:topk} with each set of logits gives two retained sets $\mathcal{K}^{\mathrm{inf}}_T$ and $\mathcal{K}^{\mathrm{full}}_T$ at the last step $T$ of the episode, drawn from the same $N$ ranked tokens.
Each retained set results from applying the rule at every step of the episode, and the number of steps that a token stays in the cache, from the step that writes it to the step that evicts it, follows from these decisions.
We compare the two sets by their Jaccard index $J = |\mathcal{K}^{\mathrm{inf}}_T \cap \mathcal{K}^{\mathrm{full}}_T| / |\mathcal{K}^{\mathrm{inf}}_T \cup \mathcal{K}^{\mathrm{full}}_T|$, against the index $E/(a+b-E)$ with $E = ab/N$ of two independent sets of sizes $a$ and $b$ among the $N$ tokens.
We compare the order of the two logits over the $N$ tokens by their Spearman correlation, and the number of steps that each token stays in the cache under the two logits by their Spearman correlation over the tokens evicted under both, and average the measures over episodes with 95\% bootstrap intervals (Table~\ref{tab:gate-states}).

\begin{table}[ht]
  \centering
  \small
  \caption{Gate logits at inference against the Full KV cache pass on the jointly trained backbone, 50 episodes of FDB v1.0 user interruption.}
  \label{tab:gate-states}
  \begin{adjustbox}{max width=\linewidth}
  \begin{tabular}{llrcccc}
    \toprule
    Backbone & Method & $M$ & Jaccard $J$ & Independent sets & Logits, Spearman & Steps in cache, Spearman \\
    \midrule
    MiniCPM-o 4.5 & DuplexKV & 32 & $0.664$ $[0.639, 0.688]$ & $0.035$ & $0.872$ $[0.867, 0.876]$ & $0.748$ $[0.739, 0.757]$ \\
     & DuplexKV & 64 & $0.835$ $[0.822, 0.848]$ & $0.074$ & $0.935$ $[0.931, 0.938]$ & $0.867$ $[0.862, 0.873]$ \\
     & DuplexKV + JET & 32 & $0.670$ $[0.649, 0.690]$ & $0.035$ & $0.861$ $[0.856, 0.867]$ & $0.746$ $[0.737, 0.754]$ \\
     & DuplexKV + JET & 64 & $0.847$ $[0.836, 0.859]$ & $0.074$ & $0.929$ $[0.925, 0.933]$ & $0.864$ $[0.858, 0.869]$ \\
    \midrule
    Raon-SpeechChat & DuplexKV & 32 & $0.865$ $[0.840, 0.891]$ & $0.020$ & $0.821$ $[0.815, 0.827]$ & $0.874$ $[0.865, 0.883]$ \\
     & DuplexKV & 64 & $0.762$ $[0.739, 0.785]$ & $0.043$ & $0.832$ $[0.825, 0.839]$ & $0.849$ $[0.840, 0.858]$ \\
     & DuplexKV + JET & 32 & $0.821$ $[0.795, 0.846]$ & $0.020$ & $0.896$ $[0.893, 0.899]$ & $0.879$ $[0.871, 0.886]$ \\
     & DuplexKV + JET & 64 & $0.774$ $[0.756, 0.793]$ & $0.042$ & $0.909$ $[0.905, 0.913]$ & $0.918$ $[0.911, 0.925]$ \\
    \bottomrule
  \end{tabular}
  \end{adjustbox}
  
\end{table}

On both backbones and at both budgets, the two retained sets reach a Jaccard index of 0.664 to 0.865, against 0.020 to 0.074 for independent sets of the same sizes.
The two logits keep their order, with a Spearman correlation of 0.821 to 0.935, and the number of steps that each token stays in the cache agrees over the whole episode with a Spearman correlation of 0.746 to 0.918.
After JET the Jaccard index differs from that of DuplexKV by at most 0.044, and the logit correlation on Raon-SpeechChat rises from 0.821 and 0.832 to 0.896 and 0.909.
Despite this difference in the hidden states that it reads, the gate ranks the tokens at inference much as it ranks them on the Full KV cache pass, which supports training it on that pass as in Section~\ref{sec:twopass}.

\end{document}